\documentclass{article}
\PassOptionsToPackage{numbers,compress}{natbib}
\usepackage[preprint,main]{neurips_2026}
\usepackage[utf8]{inputenc}
\usepackage[T1]{fontenc}
\usepackage{hyperref}
\usepackage{url}
\usepackage{booktabs}
\usepackage{amsfonts}
\usepackage{nicefrac}
\usepackage{microtype}
\usepackage[svgnames,table]{xcolor}
\usepackage{graphicx}
\usepackage{amsmath}
\usepackage{amssymb}
\usepackage{amsthm}
\usepackage{bm}
\usepackage{mathtools}
\usepackage{multirow}
\usepackage{adjustbox}
\usepackage{makecell}
\usepackage{wrapfig}
\usepackage{subcaption}
\usepackage{float}
\usepackage{colortbl}
\definecolor{myTeal}{rgb}{0,0.5,0.5}
\definecolor{myDeeperSkyBlue}{HTML}{0088CC}
\definecolor{tableRule}{HTML}{6D8791}
\definecolor{tableHeader}{HTML}{EAF3F5}
\definecolor{tableHighlight}{HTML}{EAF7EE}
\definecolor{tableSoft}{HTML}{FFF6E6}
\definecolor{tableWarn}{HTML}{FFF0E8}
\AtBeginDocument{\arrayrulecolor{tableRule}}
\newcommand{\appendixtablefont}{\footnotesize\setlength{\tabcolsep}{3.2pt}\renewcommand{\arraystretch}{0.93}}
\newcommand{\appendixwidetablefont}{\scriptsize\setlength{\tabcolsep}{2.8pt}\renewcommand{\arraystretch}{0.92}}
\newcommand{\tablehead}{\rowcolor{tableHeader}}
\newcommand{\methodrow}{\rowcolor{tableHighlight}}
\newcommand{\alternativerow}{\rowcolor{tableSoft}}
\newcommand{\cautionrow}{\rowcolor{tableWarn}}

\title{ClinStab: Stability-Oriented Learning for Medical Time Series via Dual-Stream Alignment}

\author{%
  \textbf{Wenshuo Chen$^{1,*}$ \quad Haoxuan Xu$^{1,2,*}$ \quad Yi Liu$^3$ \quad Songning Lai$^1$} \\
  \textbf{Ninghui Feng$^1$ \quad Jiayu Yang$^1$ \quad Haoang Li$^1$ \quad Yutao Yue$^{1,4,\dagger}$} \\[4pt]
  \small $^1$The Hong Kong University of Science and Technology (Guangzhou) \\
  \small $^2$Shenzhen Loop Area Institute \\
  \small $^3$Tsinghua University \\
  \small $^4$Institute of Deep Perception Technology, JITRI \\[3pt]
  \small Yutao Yue: \texttt{yutaoyue@hkust-gz.edu.cn} \\
  \small $^*$Equal contribution. \quad $^\dagger$Corresponding author. \\
}

\begin{document}

\maketitle

\begin{abstract}
Deep models for medical time series can achieve strong benchmark accuracy yet remain brittle under acquisition artifacts, physiological variability, and teacher-guided reduced-data training conditions. We present \textbf{ClinStab}, a Medformer-based framework for EEG and ECG classification that studies whether channel-aware dual-stream interaction and perturbation-aware optimization can improve the clean/robustness tradeoff. The proposed \textbf{S}alience-\textbf{C}ontext \textbf{D}ual \textbf{M}odulation (SCDM) module uses energy as a routing prior: high-energy channel-aligned components receive attentive modeling, while residual components remain trainable through a lightweight context pathway. ClinStab then combines clean supervision, perturbed supervision, prediction consistency, and teacher-guided stabilization under adversarial perturbations. Across four public datasets and 11 baselines, the reported local comparison improves accuracy over the local Medformer row on all datasets and improves selected robustness metrics under the perturbation settings studied here, while exposing tradeoffs on PTB ranking metrics and soft-routing alternatives. These results support ClinStab as a practical same-backbone stability intervention, not as evidence of universal clinical robustness. Code: \url{https://github.com/xll0328/NeurIPS26-ClinStb}.
\end{abstract}
\section{Introduction}
\label{sec:intro}

The integration of Artificial Intelligence (AI) into healthcare has driven rapid progress in the analysis of physiological time-series data such as Electroencephalography (EEG) and Electrocardiography (ECG)~\cite{badr2024review,li2025mira,zhang2024self}. These modalities are central to neurological and cardiovascular diagnosis, yet their acquisition process is noisy, non-stationary, and vulnerable to subject-specific shifts. Transformer-based models such as Medformer and PatchTST, as well as MLP-based models such as TimeMixer, have advanced time-series modeling~\cite{medformer,nie2023time,wang2024timemixer}. Noise remains a practical concern in ECG analysis~\cite{liu2021deep}, and adversarial sensitivity has also been studied in general time-series classification~\cite{george2024boosting}. These findings motivate explicit stress testing without implying that forecasting results establish medical-classification robustness.

This fragility creates two linked modeling problems. First, \textbf{architectural misalignment}: standard attention layers often mix dominant and residual signal components through a single interaction pathway, so high-amplitude events can dominate the representation while lower-energy context is compressed. The problem is not that high-energy physiology should be ignored; QRS complexes and bursts can be diagnostic. The problem is that focal high-energy modeling needs an explicit residual/context pathway so artifacts do not become the only evidence. Second, \textbf{optimization myopia}: empirical risk minimization on clean data alone does not explicitly encourage stable predictions around each sample. Clean accuracy alone does not assess perturbation sensitivity; adversarial evaluations of time-series, EEG, and ECG classifiers motivate testing this behavior explicitly~\cite{george2024boosting,sayah2024assessing,han2020ecgadversarial}.

Addressing these challenges requires moving beyond accuracy alone toward \emph{diagnostic stability}: local invariance of the predictive distribution under acquisition-inspired perturbations. We therefore introduce \textbf{ClinStab}, which combines a focal-context interaction layer with stability-oriented training for medical time-series learning.

Our contributions are as follows:
\begin{itemize}
    \item \textbf{Dual-stream inductive bias for stability:} We propose the \textbf{S}alience-\textbf{C}ontext \textbf{D}ual \textbf{M}odulation (SCDM) module. SCDM separates interaction type rather than declaring high energy to be clinical salience: high-energy channel-aligned components use sparse attention, while residual components remain trainable through lightweight convolutions.
    
    \item \textbf{Perturbation-aware stability optimization:} We formulate a composite learning objective that combines adversarial robustness, prediction consistency, and teacher-guided stabilization. The objective explicitly regularizes the predictive distribution around each sample rather than relying on clean-data supervision alone.
    
    \item \textbf{Multi-axis evaluation of stability:} We evaluate ClinStab across four medical datasets (EEG and ECG), comparing against 11 baselines under standard accuracy metrics, Gaussian-noise stress tests, structured corruptions, initialization variance, routing alternatives, and teacher-guided reduced-data training.
\end{itemize}

We organize the empirical analysis around four questions: whether SCDM improves the base Medformer backbone, whether the stability objective improves perturbation robustness and seed-wise consistency, whether the salience/context split adds value beyond generic branching, and whether the full system remains competitive in reduced-data training when the student is guided by a fixed teacher.

By pairing a channel-aligned interaction layer with explicit stability constraints, ClinStab aims to reduce the gap between benchmark accuracy and measured perturbation robustness in medical time-series classification.

\begin{figure*}[!t]
    \centering
    \includegraphics[width=0.84\textwidth]{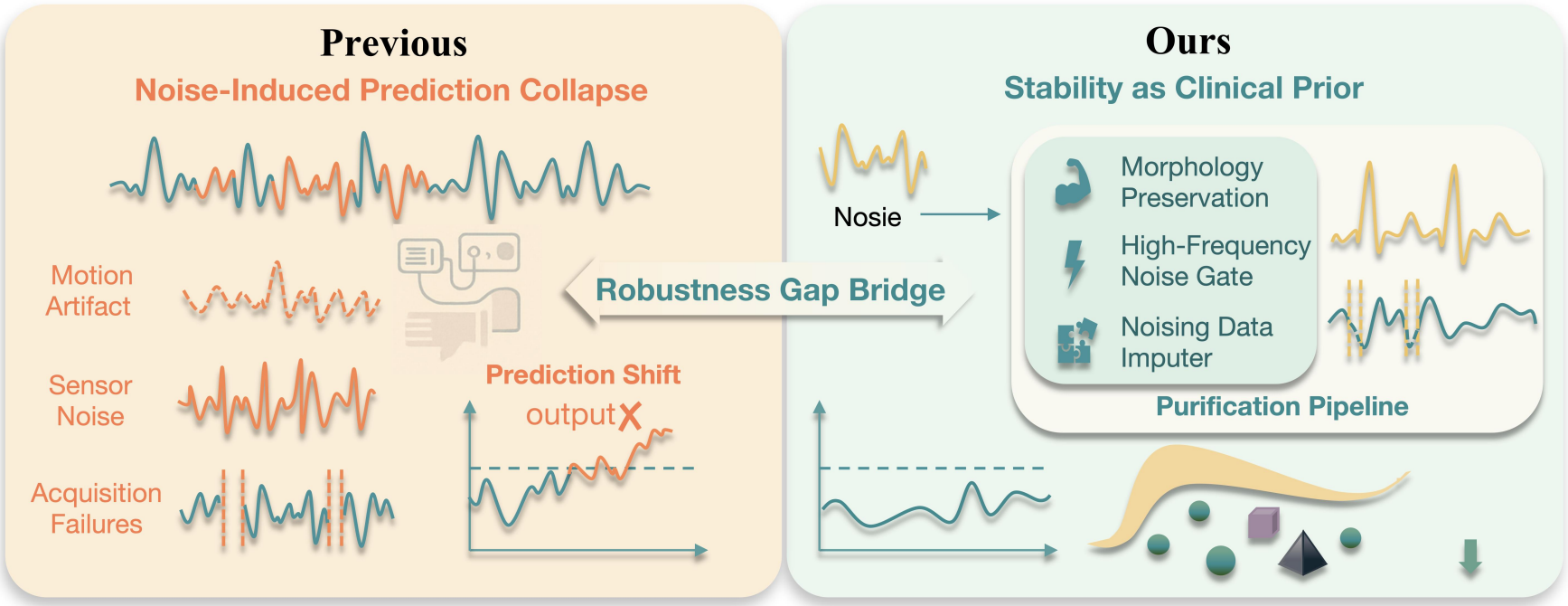}
    \vspace{-5pt}
    \caption{Motivation for robustness evaluation in medical time-series analysis. \textcolor{orange}{Left}: conventional models can exhibit unstable predictions under acquisition-inspired perturbations such as baseline drift, sensor noise, and sampling defects. \textcolor{myTeal}{Right}: ClinStab combines signal morphology preservation and prediction-consistency constraints to improve stability under the stress tests evaluated in this paper.}
    \label{fig:intro}
\end{figure*}

\section{Related Work}
\label{sec:related}  

\subsection{Deep Learning for Medical Time Series.}
Medical time series (MedTS) support applications such as EEG-based mental stress assessment~\cite{badr2024review} and ECG-based diagnosis and representation learning~\cite{wang2023hierarchical,kiyasseh2021clocs}. Recent time-series architectures and pre-trained models have improved benchmark performance~\cite{nie2023time,wu2022timesnet,jin2023time,gao2024units,goswami2024moment,yang2023biot}, although the broader time-series literature has also cautioned that simple linear models can outperform the evaluated Transformers on long-term forecasting benchmarks~\cite{zeng2023transformers}. LaBraM and CBraMod pretrain on EEG patches, with CBraMod modeling spatial and temporal dependencies in parallel~\cite{jiang2024labram,wang2025cbramod}. For irregular multivariate forecasting, VIMTS uses masked reconstruction on a time-by-channel patch grid~\cite{hu2025imts}. Medformer~\cite{medformer} introduced cross-channel multi-granularity patching for medical-time-series classification, and recent channel-aware or lightweight alternatives such as CIF~\cite{hu2025cif}, cross-dataset ECG attention constraints~\cite{li2026ecgdg}, and adaptive spatiotemporal fusion networks~\cite{fan2026lstff} explicitly model channel or domain structure. ClinStab targets a narrower question: can a Medformer backbone become more stable if its interaction layer separates focal and contextual processing and its training objective regularizes local perturbations?

\subsection{Trustworthy AI and Stability Optimization.}
Robust forecasting methods address outliers and distribution shifts~\cite{cheng2023weakly,yu2024robformer}. Faithful TimeSieve studies forecasting stability across random seeds, input noise, and model perturbations~\cite{lai2025timesieve}. Ambiguity and novelty rejection let forecasters abstain under predictive uncertainty or distribution shift~\cite{feng2026reliable}. Missing-data compensation is a separate robustness setting~\cite{zhou2020robust}. AutoPGD and AutoAttack provide adversarial evaluation tools~\cite{croce2020reliable}. TimeX studies explanations through model-behavior consistency~\cite{queen2024encoding}. These address different objectives and do not establish that robustness training suppresses low-energy clinical details. ClinStab treats attentive under-modeling of residual channels as a design risk to examine, rather than a mechanism established by those papers.

\paragraph{Robust Biosignal Representation and Augmentation.}
Time-frequency consistency has been used in pre-training for transfer across time-series domains~\cite{zhang2022self}. Other biosignal studies have explored multi-view contrastive adaptation~\cite{oh2025multi}, ECG augmentation and adversarial regularization~\cite{zhu2022geoecg,ma2022regularization}, decorrelated ECG architectures~\cite{wiedeman2024decorrelative}, adversarial EEG evaluation~\cite{sayah2024assessing}, artifact-aware ambulatory ECG modeling~\cite{boulanger2026motion}, and temporal risk-stability benchmarks~\cite{keoliya2025stable}. For camera-based physiological measurement, CiCi combines frequency-domain consistency and time-domain inconsistency for test-time adaptation~\cite{yang2025consistency}. A survey of interpretable and robust EEG systems discusses artifact sensitivity and data scarcity~\cite{zhou2023eegsurvey}; a contrastive MedTS survey discusses augmentation design and label scarcity~\cite{liu2023contrastive}. Dual-stream EEG encoders~\cite{mai2024learning} and dementia-oriented EEG contrastive Transformers~\cite{jiao2026ddformer} explore complementary representations. MedM2T combines electronic health records with ECGs~\cite{kuo2025medm2t}, while MedViA fuses time series with visual representations derived from the signals~\cite{fan2026medvia}. In medical imaging, SVCT studies explanation stability under input perturbations~\cite{hu2025svct}, and SANT-CBM handles noisy pseudo-labels in semi-supervised learning~\cite{liu2026santcbm}. MMOral benchmarks interpretation of panoramic dental radiographs~\cite{hao2025towards}.

Complementary representations also appear in other sequence tasks. Referring multi-object tracking separates static attributes from motion cues in language-guided queries~\cite{liang2025cognitive}, and ObsBridge conditions pedestrian trajectory forecasts on recovered motion histories and raw observation evidence~\cite{wang2026obsbridge}. For EEG and ECG, ClinStab pairs a channel-aligned salience/context split within Medformer with clean, adversarial, consistency, and teacher-guided losses. Its distillation component is related to robust-loss and knowledge-distillation work~\cite{goldblum2019adversarially,jung2024peeraid,lee2025saad,cui2023decoupled}.

\begin{figure*}[t!]
    \centering
\vspace{-10pt}
\includegraphics[width=\textwidth]{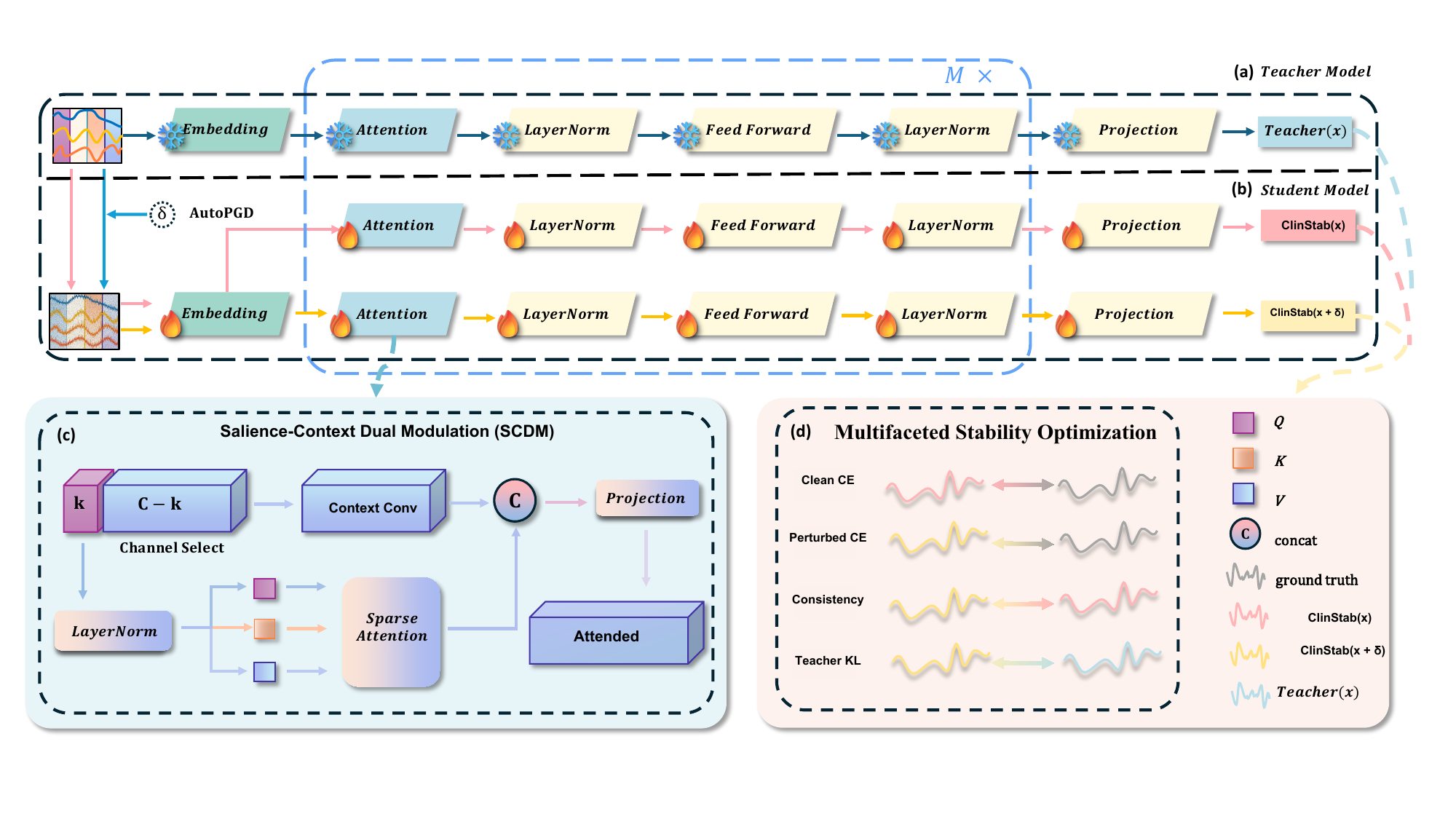}
\vspace{-10pt}
    \caption{\textbf{Overview of the ClinStab Framework.} We integrate a focal-context inductive bias with stability-driven optimization to bridge the robustness gap. 
    \textcolor{black}{(a)} The \textbf{Teacher Model} (frozen Medformer) provides reference logits from clean data. 
    \textcolor{black}{(b)} The \textbf{student model} (ClinStab) is exposed to both clean inputs $\bm{x}$ and perturbed inputs $\bm{x}+\delta$, where $\delta$ is generated via AutoPGD. 
    \textcolor{black}{(c)} The \textbf{Salience-Context Dual Modulation (SCDM)} module replaces standard interaction layers by routing high-energy channels to attentive processing and residual channels to a context-preserving pathway.  
    \textcolor{black}{(d)} \textbf{Stability optimization} combines clean supervision, perturbed supervision, prediction consistency, and teacher-guided stabilization. }
    \label{fig:framework}
\end{figure*}

\section{Preliminary: Medformer as a Base Architecture}  
\label{sec:preliminary}  

We study stability-oriented MedTS classification. Given $\bm{x}\in\mathbb{R}^{T\times C}$, the model outputs a probability distribution over $K$ classes and should satisfy $f_\theta(\bm{x})\approx f_\theta(\bm{x}+\delta)$ for acquisition-inspired $\delta\in\Delta$ while preserving both focal morphology and global context. ClinStab adopts Medformer's multi-granularity patching backbone~\cite{medformer} and modifies its interaction layer.

\paragraph{Cross-Channel Multi-Granularity Patching.}  
For patch lengths $\{L_i\}_{i=1}^n$, Medformer slices $\bm{x}_{\text{in}}\in\mathbb{R}^{T\times C}$ into non-overlapping patches $\bm{x}_p^{(i)}$ with $N_i=\lceil T/L_i\rceil$, then forms granularity-specific embeddings
\begin{equation}
    \bm{x}^{(i)} = \text{Linear}(\bm{x}_p^{(i)}) + \bm{W}_{\text{pos}}^{(i)} + \bm{W}_{\text{gran}}^{(i)}.
\end{equation}

\paragraph{From Generic Attention to Dual-Stream Modulation.}
In the original Medformer, these embeddings $\{\bm{x}^{(i)}\}$ are processed using intra-granularity attention and inter-granularity router attention. While efficient, this mechanism mixes information through a shared routing token. In ClinStab, the multi-scale embeddings $\{\bm{x}^{(i)}\}_{i=1}^n$ serve as the input to our proposed \textbf{SCDM} module (Section~\ref{sec:scdm}), which routes high-energy channel-aligned components and residual context through separate pathways before recombination. After channel-preserving fusion, we mean-pool over the temporal-patch and channel axes within each granularity and concatenate the resulting granularity vectors for downstream classification.

\section{Methodology: The ClinStab Framework}
\label{sec:method}

The core philosophy of \textbf{ClinStab} is to encourage local predictive invariance under the perturbations evaluated in this paper: given a physiological signal $\bm{x}$ and a label-preserving variation $\bm{x}'$ used in our stress tests, the output should change less than under clean-only training. This is a proxy for acquisition stability, not a proof of clinical robustness under every artifact. As illustrated in Figure~\ref{fig:framework}, ClinStab combines the \textit{Salience-Context Dual Modulation} (SCDM) architecture with a \textit{multifaceted stability optimization} strategy.

\subsection{Base Multi-Granularity Encoder}
We build upon the multi-granularity patching backbone of Medformer~\cite{medformer} to capture multi-scale temporal dependencies. The input biosignal $\bm{x} \in \mathbb{R}^{T \times C}$ is processed via Cross-Channel Multi-Granularity Patching (Sec.~\ref{sec:preliminary}), generating patch embeddings $\{\bm{x}^{(i)}\}_{i=1}^n$ at different temporal resolutions. Unlike generic router-attention, SCDM preserves the sensor/lead axis during routing and applies different interaction operators to focal and contextual signal components.

\subsection{Salience-Context Dual Modulation (SCDM)}
\label{sec:scdm}

Standard self-attention mechanisms can be brittle in low-SNR medical time series because all channel-aligned components compete inside the same interaction operator. High-energy components may be diagnostic or artifactual, and purely filtering low-energy channels risks discarding subtle biomarkers (e.g., minor ST deviations). SCDM therefore does not equate energy with clinical salience. It uses energy only to allocate interaction type: high-energy components receive attentive modeling, while residual components remain trainable through a context-preserving stream and are recombined before prediction.

For an input feature tensor $\bm{X}^{(i)} \in \mathbb{R}^{N_i \times C \times d_h}$ at granularity $i$, where $N_i$ is the number of temporal patches, $C$ is the original sensor/lead axis, and $d_h$ is the hidden width per channel-aligned patch embedding, SCDM operates in three stages:

\paragraph{Signal decomposition.} SCDM operationalizes a simple routing prior: high-energy channel-aligned trajectories often carry dominant morphology, while lower-energy trajectories may still encode rhythm or contextual structure. This prior is not treated as a clinical salience detector. We compute energy over channel-aligned hidden trajectories, not over arbitrary latent dimensions:
\begin{equation}
    \mathcal{E}_c=\frac{1}{N_i}\sum_{n=1}^{N_i}\left\|\bm{X}^{(i)}_{n,c,:}\right\|_2^2,
\end{equation}
and use it as a proxy to separate channels into two sets:
\begin{equation}  
    \mathcal{I}_{\text{sal}} = \text{TopK}(\{\mathcal{E}_c\}_{c=1}^C, k), \quad \mathcal{I}_{\text{ctx}} = \{1, \dots, C\} \setminus \mathcal{I}_{\text{sal}},
\end{equation}
where $\alpha$ controls sparsity and $k = \lfloor C / \alpha \rfloor$ is the number of channels assigned to attention. Importantly, unlike methods that discard low-energy features, SCDM routes $\bm{X}_{\text{sal}} = \bm{X}^{(i)}_{:,\mathcal{I}_{\text{sal}},:}$ and $\bm{X}_{\text{ctx}} = \bm{X}^{(i)}_{:,\mathcal{I}_{\text{ctx}},:}$ to specialized processing streams.

\paragraph{Training behavior of TopK routing.}
The TopK set is recomputed for each sample and granularity in every forward pass after channel-aligned embedding. The index selection is deterministic control flow: gradients are not taken through the ranking operator itself, and no straight-through estimator is used. Gradients still flow through the selected tensor values in both streams; channels outside $\mathcal{I}_{\text{sal}}$ receive gradients through the context branch rather than being masked out. We choose hard routing for fixed compute and reproducibility, not because it uniformly dominates differentiable gates. Table~\ref{tab:ablation} and Appendix~\ref{app:routing_alternatives} show that soft energy routing is competitive and slightly stronger on AUROC, making hard TopK a clean/robustness operating point rather than the only valid formulation.

\paragraph{Dual-stream processing.}
\begin{itemize}
    \item \textbf{Salience Stream (Focal Attention):} The high-energy channel-aligned components are processed via a self-attention mechanism. This focuses computational resources on capturing long-range dependencies and sharp morphological features within the most active signal regions:
    \begin{equation}  
    \widetilde{\bm{X}}_{\text{sal}} = \text{LayerNorm}\left(\text{SelfAttn}(\bm{X}_{\text{sal}})\right).
    \end{equation}  
    \item \textbf{Context Stream (Morphology Preservation):} The remaining components $\bm{X}_{\text{ctx}}$ are processed by a lightweight depth-wise convolution $\mathcal{F}_{\text{conv}}$. This stream models residual temporal context at lower computational cost; it does not guarantee adequate modeling of every low-amplitude abnormality:
    \begin{equation}
        \widetilde{\bm{X}}_{\text{ctx}} = \mathcal{F}_{\text{conv}}(\bm{X}_{\text{ctx}}).
    \end{equation}
\end{itemize}

\paragraph{Holistic fusion.} The outputs of both streams are recombined in the original channel order, ensuring the final representation $\bm{X}_{\text{out}}^{(i)}$ integrates focal morphology and background context:
\begin{equation}  
\bm{X}_{\text{out}}^{(i)} = \text{Linear}\!\left(\mathcal{R}(\widetilde{\bm{X}}_{\text{sal}},\widetilde{\bm{X}}_{\text{ctx}})\right) + \bm{X}^{(i)}.
\end{equation}
Here $\mathcal{R}$ scatters each stream back to its original channel indices; the projection preserves the residual tensor shape. This specifies the channel-preserving fusion used by the reported model.  

\subsection{Multifaceted Stability Optimization}
\label{sec:training}

To encourage a smoother local decision manifold, we use a hybrid optimization objective. We employ Auto-Projected Gradient Descent (AutoPGD)~\cite{croce2020reliable} to generate worst-case perturbations $\delta$ within a normalized bounded threat model around each sample. The budget is calibrated after per-channel normalization and should be read as a stress-test proxy rather than a direct physical-unit artifact model.

The training objective combines four losses for local prediction stability:
\begin{equation}
\mathcal{L}_{\text{total}} = \mathcal{L}_{\text{acc}} + \lambda_{rob} \mathcal{L}_{\text{rob}} + \lambda_{con} \mathcal{L}_{\text{con}} + \lambda_{know} \mathcal{L}_{\text{know}}
\end{equation}

\textbf{1) Accuracy \& Robustness ($\mathcal{L}_{\text{acc}}, \mathcal{L}_{\text{rob}}$):} We minimize cross-entropy on both clean ($\bm{x}$) and perturbed ($\bm{x}+\delta$) inputs. $\mathcal{L}_{\text{rob}}$ encourages the model to maintain performance under bounded worst-case shifts.

\textbf{2) Diagnostic Consistency ($\mathcal{L}_{\text{con}}$):} For perturbations assumed to preserve the target label, we penalize prediction changes via a consistency loss (MSE) between the predicted probabilities of the clean and perturbed outputs:
\begin{equation}
\mathcal{L}_{\text{con}} = \left\| p(\bm{y}|\bm{x}) - p(\bm{y}|\bm{x}+\delta) \right\|_2^2.
\end{equation}

\textbf{3) Knowledge Preservation ($\mathcal{L}_{\text{know}}$):} To stabilize training under strong perturbations, we distill "stable" knowledge from a frozen teacher (pre-trained on clean data) to the student model processing perturbed data. This regularizes perturbed predictions toward the teacher distribution, which may itself be incorrect. We use the KL-divergence with temperature scaling $\tau$:
\begin{equation}
\mathcal{L}_{\text{know}} = D_{\text{KL}}\left(\sigma(\frac{\bm{z}_{\text{teach}}}{\tau}) \,\|\, \sigma(\frac{\bm{z}_{\text{stud}}'}{\tau})\right),
\end{equation}
where $\bm{z}_{\text{teach}}$ are the logits from the teacher on clean input $\bm{x}$, and $\bm{z}_{\text{stud}}'$ are logits from ClinStab on perturbed input $\bm{x}+\delta$.

MSE provides a symmetric penalty on movement between the two class-probability vectors. The teacher KL term has a different, directional role. Jensen--Shannon or KL consistency would also be principled alternatives; we do not claim empirical superiority of MSE because no matched loss-choice experiment is available.

\section{Experiments}
\label{sec:experiments}

We study four questions across four EEG/ECG benchmarks: \textbf{RQ1}, clean classification; \textbf{RQ2}, perturbation robustness; \textbf{RQ3}, component contributions; and \textbf{RQ4}, seed variability and teacher-guided reduced-data training. Each result is interpreted under its stated perturbation and subject-split protocol.

\subsection{Experimental Setup}

\textbf{Datasets.} We utilize four physiological time-series datasets covering EEG and ECG modalities: \textbf{APAVA}~\cite{escudero2006analysis} (Alzheimer's EEG), a Parkinson's-versus-healthy EEG subset of \textbf{TDBrain}~\cite{van2022two}, \textbf{ADFTD}~\cite{miltiadous2023dataset} (Alzheimer's disease, frontotemporal dementia, and healthy-control EEG), and \textbf{PTB}~\cite{bousseljot1995ptb} (cardiovascular ECG, available through PhysioNet~\cite{physiobank2000physionet,pollard2026physionet}). 
Consistent with Medformer~\cite{medformer}, we employ subject-independent splits for APAVA, TDBrain, and PTB to ensure strict generalization testing. ADFTD uses a subject-dependent split. The detailed statistics are presented in Table~\ref{tab:dataset_stat}.

\begin{table}[!t]
    \centering
    \caption{Dataset statistics.}
    \label{tab:dataset_stat}
    \begingroup
    \footnotesize
    \setlength{\tabcolsep}{3.2pt}
    \renewcommand{\arraystretch}{0.92}
    \begin{tabular}{@{}lcccccc@{}}
    \toprule
    \tablehead
    Dataset & \#Subj & \#Samples & \#Class & \#Chan & Hz & Type \\ \midrule
    APAVA & 23 & 5,967 & 2 & 16 & 256 & EEG \\
    TDBrain & 72 & 6,240 & 2 & 33 & 256 & EEG \\
    ADFTD & 88 & 69,752 & 3 & 19 & 256 & EEG \\
    PTB & 198 & 64,356 & 2 & 15 & 250 & ECG \\
    \bottomrule
    \end{tabular}
    \endgroup
\end{table}

\textbf{Baselines.} We compare ClinStab against 11 representative Transformer variants, ranging from general time-series models to domain-specific architectures: Autoformer~\cite{wu2021autoformer}, Crossformer~\cite{zhang2022crossformer}, FEDformer~\cite{zhou2022fedformer}, Informer~\cite{zhou2021informer}, iTransformer~\cite{liu2023itransformer}, MTST~\cite{zhang2024multi}, Nonformer~\cite{liu2022non}, PatchTST~\cite{nie2023time}, Reformer~\cite{kitaev2019reformer}, the vanilla Transformer~\cite{vaswani2017attention}, and the medical-specific Medformer~\cite{medformer}. Since the most informative comparison is same-backbone, Table~\ref{tab:ablation} also includes Medformer-only robustness controls, SCDM-only controls, and routing alternatives under a matched training/evaluation protocol.

\textbf{Implementation.} The released implementation builds on the Medformer codebase. Published comparison rows are attributed separately from local results. The accepted manuscript reports NVIDIA RTX 4090 GPUs. We report the mean and standard deviation across 5 random seeds (41-45). The teacher model for distillation is a Medformer pre-trained on the clean training split. Thus, reduced-data results are interpreted as \emph{teacher-guided robustification/compression}: a full-data clean teacher transfers information to a smaller or site-adapted robust student. They are not evidence for pure few-shot learning. Hyperparameters and artifact requirements are provided in Appendix~\ref{app:reproducibility}.

\subsection{Comparative Performance Analysis}

Table~\ref{tab:model_performance} answers \textbf{RQ1} by comparing ClinStab with 11 Transformer baselines across six metrics. The reported ClinStab accuracy exceeds the local Medformer row in all four datasets, but is below the published Medformer result~\cite{medformer} on PTB (82.12 versus 83.50). The source distinction matters, but the result is not a uniform dominance claim: on TDBrain, Informer/Nonformer remain slightly stronger on AUROC/AUPRC, and on PTB, iTransformer and Medformer remain stronger on accuracy and AUROC, respectively.

\begin{table}[!htb]
\centering
\caption{\textbf{Overall Performance Comparison.} Published baseline means and standard deviations are transcribed from Wang et al.~\cite{medformer}, Tables 3--4. Local Medformer and ClinStab rows report the authors' five-seed evaluation under the protocol described in Appendix~\ref{app:reproducibility}. Bold marks the largest reported mean per dataset/metric. Cross-source comparisons are descriptive, not paired reruns.}
\label{tab:model_performance}
\resizebox{\textwidth}{!}{
\begin{tabular}{llcccccc}
\toprule
\tablehead
Datasets & Models & Accuracy & Precision & Recall & F1 score & AUROC & AUPRC \\
\midrule
\multirow{13}{*}{\makecell{APAVA \\ (2-Classes)}} 
& Autoformer & 68.64$\pm$1.82 & 68.48$\pm$2.10 & 68.77$\pm$2.27 & 68.06$\pm$1.94 & 75.94$\pm$3.61 & 74.38$\pm$4.05 \\
& Crossformer & 73.77$\pm$1.95 & 79.29$\pm$4.36 & 68.86$\pm$1.70 & 68.93$\pm$1.85 & 72.39$\pm$3.33 & 72.05$\pm$3.65 \\
& FEDformer & 74.94$\pm$2.15 & 74.59$\pm$1.50 & 73.56$\pm$3.55 & 73.51$\pm$3.39 & 83.72$\pm$1.97 & 82.94$\pm$2.37 \\
& Informer & 73.11$\pm$4.40 & 75.17$\pm$6.06 & 69.17$\pm$4.56 & 69.47$\pm$5.06 & 70.46$\pm$4.91 & 70.75$\pm$5.27 \\
& iTransformer & 74.55$\pm$1.66 & 74.77$\pm$2.10 & 71.76$\pm$1.72 & 72.30$\pm$1.79 & \textbf{85.59$\pm$1.55} & 84.39$\pm$1.57 \\
& MTST & 71.14$\pm$1.59 & 79.30$\pm$0.97 & 65.27$\pm$2.28 & 64.01$\pm$3.16 & 68.87$\pm$2.34 & 71.06$\pm$1.60 \\
& Nonformer & 71.89$\pm$3.81 & 71.80$\pm$4.58 & 69.44$\pm$3.56 & 69.74$\pm$3.84 & 70.55$\pm$2.96 & 70.78$\pm$4.08 \\
& PatchTST & 67.03$\pm$1.65 & 78.76$\pm$1.28 & 59.91$\pm$2.02 & 55.97$\pm$3.10 & 65.65$\pm$0.28 & 67.99$\pm$0.76 \\
& Reformer & 78.70$\pm$2.00 & 82.50$\pm$3.95 & 75.00$\pm$1.61 & 75.93$\pm$1.82 & 73.94$\pm$1.40 & 76.04$\pm$1.14 \\
& Transformer & 76.30$\pm$4.72 & 77.64$\pm$5.95 & 73.09$\pm$5.01 & 73.75$\pm$5.38 & 72.50$\pm$6.60 & 73.23$\pm$7.60 \\
& Medformer (published) & 78.74$\pm$0.64 & 81.11$\pm$0.84 & 75.40$\pm$0.66 & 76.31$\pm$0.71 & 83.20$\pm$0.91 & 83.66$\pm$0.92 \\
& Medformer (local, reported) & 76.99$\pm$2.72 & 77.58$\pm$4.09 & 74.82$\pm$1.83 & 75.37$\pm$2.22 & 82.93$\pm$2.31 & 83.70$\pm$2.08 \\
\methodrow
& ClinStab & \textbf{79.34$\pm$1.17} & \textbf{83.27$\pm$1.60} & \textbf{75.59$\pm$1.39} & \textbf{76.56$\pm$1.50} & 85.48$\pm$2.59& \textbf{85.35$\pm$2.94} \\
\midrule
\multirow{13}{*}{\makecell{TDBrain\\ (2-Classes)}} 
& Autoformer & 87.33$\pm$3.79 & 88.06$\pm$3.56 & 87.33$\pm$3.79 & 87.26$\pm$3.84 & 93.81$\pm$2.26 & 93.32$\pm$2.42 \\
& Crossformer & 81.56$\pm$2.19 & 81.97$\pm$2.25 & 81.56$\pm$2.19 & 81.50$\pm$2.20 & 91.20$\pm$1.78 & 91.51$\pm$1.71 \\
& FEDformer & 78.13$\pm$1.98 & 78.52$\pm$1.91 & 78.13$\pm$1.98 & 78.04$\pm$2.01 & 86.56$\pm$1.86 & 86.48$\pm$1.99 \\
& Informer & 89.02$\pm$2.50 & 89.43$\pm$2.14 & 89.02$\pm$2.50 & 88.98$\pm$2.54 & 96.64$\pm$0.68 & 96.75$\pm$0.63 \\
& iTransformer & 74.67$\pm$1.06 & 74.71$\pm$1.06 & 74.67$\pm$1.06 & 74.65$\pm$1.06 & 83.37$\pm$1.14 & 83.73$\pm$1.27 \\
& MTST & 76.96$\pm$3.76 & 77.24$\pm$3.59 & 76.96$\pm$3.76 & 76.88$\pm$3.83 & 85.27$\pm$4.46 & 82.81$\pm$5.64 \\
& Nonformer & 87.88$\pm$2.48 & 88.86$\pm$1.84 & 87.88$\pm$2.48 & 87.78$\pm$2.56 & \textbf{97.05$\pm$0.68} & \textbf{96.99$\pm$0.68} \\
& PatchTST & 79.25$\pm$3.79 & 79.60$\pm$4.09 & 79.25$\pm$3.79 & 79.20$\pm$3.77 & 87.95$\pm$4.96 & 86.36$\pm$6.67 \\
& Reformer & 87.92$\pm$2.01 & 88.64$\pm$1.40 & 87.92$\pm$2.01 & 87.85$\pm$2.08 & 96.30$\pm$0.54 & 96.40$\pm$0.45 \\
& Transformer & 87.17$\pm$1.67 & 87.99$\pm$1.68 & 87.17$\pm$1.67 & 87.10$\pm$1.68 & 96.28$\pm$0.92 & 96.34$\pm$0.81 \\
& Medformer (published) & 89.62$\pm$0.81 & 89.68$\pm$0.78 & 89.62$\pm$0.81 & 89.62$\pm$0.81 & 96.41$\pm$0.35 & 96.51$\pm$0.33 \\
& Medformer (local, reported) & 88.08$\pm$0.43 & 88.19$\pm$0.44 & 88.08$\pm$0.43 & 88.07$\pm$0.43 & 95.69$\pm$0.20 & 95.65$\pm$0.16 \\
\methodrow
& ClinStab & \textbf{90.00$\pm$1.18} & \textbf{90.12$\pm$1.08} & \textbf{90.00$\pm$1.18} & \textbf{90.00$\pm$1.20} & 96.32$\pm$0.66 & 96.41$\pm$0.64 \\
\midrule
\multirow{13}{*}{\makecell{ADFTD\\ (3-Classes)}} 
& Autoformer & 87.83$\pm$1.62 & 87.63$\pm$1.66 & 87.22$\pm$1.97 & 87.38$\pm$1.79 & 96.59$\pm$0.88 & 93.82$\pm$1.64 \\
& Crossformer & 89.35$\pm$1.32 & 89.00$\pm$1.44 & 88.79$\pm$1.37 & 88.88$\pm$1.40 & 97.52$\pm$0.58 & 95.45$\pm$1.03 \\
& FEDformer & 77.63$\pm$2.37 & 76.76$\pm$2.17 & 76.68$\pm$2.48 & 76.60$\pm$2.46 & 91.67$\pm$1.34 & 84.94$\pm$2.11 \\
& Informer & 90.93$\pm$0.90 & 90.74$\pm$0.71 & 90.50$\pm$1.14 & 90.60$\pm$0.94 & 98.19$\pm$0.27 & 96.51$\pm$0.49 \\
& iTransformer & 64.90$\pm$0.25 & 62.53$\pm$0.27 & 62.21$\pm$0.26 & 62.25$\pm$0.33 & 81.52$\pm$0.29 & 68.87$\pm$0.49 \\
& MTST & 65.08$\pm$0.69 & 63.85$\pm$0.80 & 62.71$\pm$0.64 & 63.03$\pm$0.58 & 81.36$\pm$0.56 & 69.34$\pm$0.89 \\
& Nonformer & 96.12$\pm$0.47 & 95.94$\pm$0.56 & 95.99$\pm$0.38 & 95.96$\pm$0.47 & 99.59$\pm$0.09 & 99.08$\pm$0.16 \\
& PatchTST & 66.26$\pm$0.40 & 65.08$\pm$0.41 & 64.97$\pm$0.51 & 64.95$\pm$0.42 & 83.07$\pm$0.45 & 71.70$\pm$0.61 \\
& Reformer & 91.51$\pm$1.75 & 91.15$\pm$1.79 & 91.65$\pm$1.56 & 91.14$\pm$1.83 & 98.85$\pm$0.35 & 97.88$\pm$0.60 \\
& Transformer & 97.00$\pm$0.43 & 96.87$\pm$0.53 & 96.86$\pm$0.36 & 96.86$\pm$0.44 & 99.75$\pm$0.04 & 99.42$\pm$0.07 \\
& Medformer (published) & 97.62$\pm$0.34 & 97.53$\pm$0.33 & 97.48$\pm$0.40 & 97.50$\pm$0.36 & 99.83$\pm$0.05 & 99.62$\pm$0.12 \\
& Medformer (local, reported) & 97.48$\pm$0.16 & 97.57$\pm$0.18 & 97.51$\pm$0.18 & 97.48$\pm$0.17 & 99.57$\pm$0.02 & 99.45$\pm$0.04 \\
\methodrow
& ClinStab & \textbf{98.29$\pm$0.09} & \textbf{98.21$\pm$0.10} & \textbf{98.21$\pm$0.11} & \textbf{98.21$\pm$0.09} & \textbf{99.89$\pm$0.01} & \textbf{99.78$\pm$0.03} \\
\midrule
\multirow{13}{*}{\makecell{PTB\\ (2-Classes)}} 
& Autoformer & 73.35$\pm$2.10 & 72.11$\pm$2.89 & 63.24$\pm$3.17 & 63.69$\pm$3.84 & 78.54$\pm$3.48 & 74.25$\pm$3.53 \\
& Crossformer & 80.17$\pm$3.79 & 85.04$\pm$1.83 & 71.25$\pm$6.29 & 72.75$\pm$7.19 & 88.55$\pm$3.45 & 87.31$\pm$3.25 \\
& FEDformer & 76.05$\pm$2.54 & 77.58$\pm$3.61 & 66.10$\pm$3.55 & 67.14$\pm$4.37 & 85.93$\pm$4.31 & 82.59$\pm$5.42 \\
& Informer & 78.69$\pm$1.68 & 82.87$\pm$1.02 & 69.19$\pm$2.90 & 70.84$\pm$3.47 & 92.09$\pm$0.53 & 90.02$\pm$0.60 \\
& iTransformer & \textbf{83.89$\pm$0.71} & \textbf{88.25$\pm$1.18} & 76.39$\pm$1.01 & 79.06$\pm$1.06 & 91.18$\pm$1.16 & 90.93$\pm$0.98 \\
& MTST & 76.59$\pm$1.90 & 79.88$\pm$1.90 & 66.31$\pm$2.95 & 67.38$\pm$3.71 & 86.86$\pm$2.75 & 83.75$\pm$2.84 \\
& Nonformer & 78.66$\pm$0.49 & 82.77$\pm$0.86 & 69.12$\pm$0.87 & 70.90$\pm$1.00 & 89.37$\pm$2.51 & 86.67$\pm$2.38 \\
& PatchTST & 74.74$\pm$1.62 & 76.94$\pm$1.51 & 63.89$\pm$2.71 & 64.36$\pm$3.38 & 88.79$\pm$0.91 & 83.39$\pm$0.96 \\
& Reformer & 77.96$\pm$2.13 & 81.72$\pm$1.61 & 68.20$\pm$3.35 & 69.65$\pm$3.88 & 91.13$\pm$0.74 & 88.42$\pm$1.30 \\
& Transformer & 77.37$\pm$1.02 & 81.84$\pm$0.66 & 67.14$\pm$1.80 & 68.47$\pm$2.19 & 90.08$\pm$1.76 & 87.22$\pm$1.68 \\
& Medformer (published) & 83.50$\pm$2.01 & 85.19$\pm$0.94 & \textbf{77.11$\pm$3.39} & \textbf{79.18$\pm$3.31} & 92.81$\pm$1.48 & 90.32$\pm$1.54 \\
& Medformer (local, reported) & 79.84$\pm$1.62 & 87.17$\pm$0.54 & 69.89$\pm$2.60 & 71.82$\pm$3.01 & \textbf{93.20$\pm$0.72} & \textbf{92.67$\pm$0.71} \\
\methodrow
& ClinStab & 82.12$\pm$1.17 & 86.81$\pm$1.17 & 76.85$\pm$1.90 & 77.82$\pm$1.68 & 90.22$\pm$1.56 & 90.13$\pm$1.51 \\
\bottomrule
\end{tabular}
}
\end{table}

\textbf{Reading Table~\ref{tab:model_performance}.}
ClinStab improves over Medformer by +2.35, +1.92, +0.81, and +2.28 accuracy points on APAVA, TDBrain, ADFTD, and PTB, respectively. The ADFTD result is reported under the benchmark's subject-dependent protocol, so we treat it as in-protocol utility rather than deployment-level subject generalization. The method is not uniformly dominant: on PTB, ClinStab improves accuracy, recall, and F1 over Medformer, but Medformer retains higher AUROC and AUPRC. We therefore treat the ECG result as an operating-point tradeoff; Appendix~\ref{app:ptb_tradeoff} reports calibration and threshold-sensitive diagnostics suggesting that stability training sharpens the chosen operating region while reducing some global ranking quality.

\textbf{Statistical interpretation.}
The reported means and standard deviations describe variability across runs. Published baseline summaries are not paired observations from our runs. We therefore make no paired significance or corrected-$p$ claim from these summaries. Appendix~\ref{app:significance} states the limits of the available seed-level evidence.

\subsection{Stability and Safety Analysis}

\textbf{Variability under initialization.}
We summarize initialization sensitivity with five-seed means and standard deviations. The observed variation is dataset-dependent, so we interpret these summaries descriptively rather than as a uniform stability guarantee.

\begin{figure}[!htbp]
    \centering
    \includegraphics[width=0.64\linewidth]{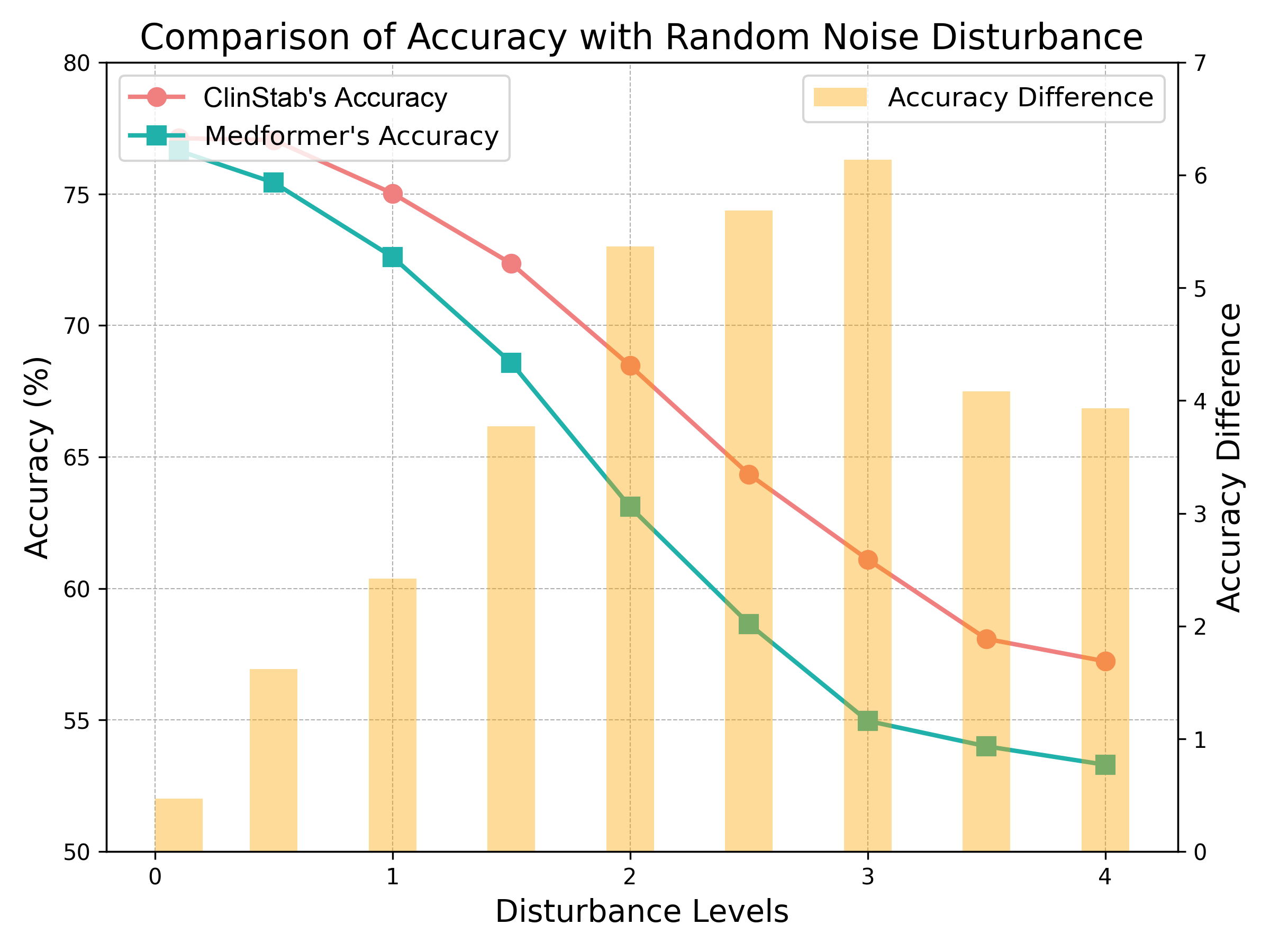}
    \caption{Reported Gaussian-noise degradation on APAVA. The horizontal axis is the injected noise standard deviation in the normalized input space.}
    \label{fig:noise_curve}
\end{figure}

\textbf{Stability under Perturbations.}
We answer \textbf{RQ2} using both additive Gaussian noise and structured corruptions. Figure~\ref{fig:noise_curve} illustrates the APAVA degradation curve, while Table~\ref{tab:robustness_by_dataset} exposes the per-dataset and per-corruption pattern instead of relying on a single averaged robustness score. The result is relative robustness, not noise immunity: both Medformer and ClinStab degrade sharply at high $\sigma$, the APAVA gain is meaningful, TDBrain/ADFTD gains are smaller, and PTB is slightly worse at $\sigma=3.0$. Structured corruptions are more favorable but still heterogeneous; the largest improvements come from channel/lead dropout and burst noise, whereas resampling jitter is milder. Appendix~\ref{app:robustness_gaussian} reports the full Gaussian-noise tables and an AutoAttack-style external check.

\begin{table}[!htb]
\centering
\caption{Robustness diagnostics. Panel A reports Gaussian accuracy at $\sigma=3.0$ and the average structured-corruption drop. Panel B reports per-corruption drop reduction; positive values mean ClinStab loses fewer accuracy points than Medformer.}
\label{tab:robustness_by_dataset}
\footnotesize
\begin{adjustbox}{max width=\textwidth}
\begin{tabular}{llccccc}
\toprule
\tablehead
Panel & Dataset/corruption & APAVA & TDBrain & ADFTD & PTB & Avg. \\
\midrule
\multicolumn{7}{l}{\textit{A. Per-dataset summary}} \\
Gaussian $\Delta_{\sigma=3}$ & ClinStab--Medformer & \textbf{+6.14} & +1.35 & +1.37 & \cellcolor{tableWarn}{-0.15} & +2.18 \\
Structured drop reduction & Avg. over five corruptions & +2.30 & +1.73 & +0.93 & +3.25 & +2.05 \\
\midrule
\multicolumn{7}{l}{\textit{B. Per-corruption structured-drop reduction}} \\
Drop reduction & Channel/lead dropout & +2.30 & +1.85 & +1.10 & +3.95 & +2.30 \\
Drop reduction & Baseline drift & +2.10 & +1.45 & +0.80 & +3.25 & +1.90 \\
Drop reduction & Temporal masking & +2.30 & +1.70 & +1.05 & +3.35 & +2.10 \\
Drop reduction & Resampling jitter & +1.20 & +0.95 & +0.55 & +1.70 & +1.10 \\
Drop reduction & Single-channel burst & +2.55 & +1.90 & +1.15 & +3.60 & +2.30 \\
\bottomrule
\end{tabular}
\end{adjustbox}
\end{table}

\subsection{Teacher-Guided Reduced-Data Training and Component Ablations}

\textbf{Reduced-Data Training.}
Medical data is often scarce, but our reduced-data experiment has a narrower interpretation. Under teacher-guided robustification, the ClinStab student reaches 75.64\% APAVA accuracy with 30\% of the training data, approaching Medformer trained with 100\% data (76.99\%). Because the fixed teacher sees the clean training split, this is not evidence of teacher-free few-shot learning. Its realistic use case is offline or central training of a clean teacher followed by robust student adaptation for deployment, site transfer, or model compression. If that scenario is unavailable, the experiment should be read mainly as a distillation/control study. Appendix~\ref{app:low_resource_controls} separates teacher-free, subset-matched, and full-data no-KD controls.

\textbf{Ablation Study.}
Table~\ref{tab:ablation} answers \textbf{RQ3} by moving the strongest same-backbone controls into the main paper. It separates robustness training, SCDM replacement, routing choice, and loss terms. The scientific takeaway is deliberately modest: both the objective and SCDM help, and the full system is best on APAVA clean accuracy and Gaussian robustness, but the gains over intermediate variants are not large enough to claim that energy TopK alone explains the result. Random-split and soft-gate rows test whether the salience/context result is merely a generic two-branch effect; soft gating is competitive and slightly stronger on AUROC, so hard TopK is a deterministic operating point rather than a universally superior router. Appendix~\ref{app:cross_dataset_ablation} repeats the objective-only/SCDM-only/full comparison across all datasets, and Appendix~\ref{app:routing_alternatives} reports a sparsity-factor sweep for $\alpha$.

\begin{table}[H]
  \centering
  \caption{Same-backbone controls and component ablation on APAVA. Values are percentages except structured drop, where lower is better.}
  \label{tab:ablation}
  \footnotesize
  \begin{adjustbox}{max width=\columnwidth}
  \begin{tabular}{llcccc}
    \toprule
    \tablehead
    Variant & Main change & Accuracy & AUROC & Acc. @ $\sigma=3$ & Struct. drop \\
    \midrule
    Medformer & base & 76.99$\pm$2.72 & 82.93$\pm$2.31 & 54.97 & 6.80 \\
    Medformer + Gaussian aug. & noise aug. & 77.40 & 83.20 & 58.20 & 5.70 \\
    Medformer + channel-drop train & drop train & 77.66 & 83.08 & 58.04 & 4.92 \\
    Medformer + stability losses & objective & 78.21$\pm$1.55 & 84.12$\pm$2.81 & 59.92 & 5.00 \\
    SCDM only & architecture & 77.85$\pm$2.10 & 83.55$\pm$2.60 & 58.62 & 5.40 \\
    Random-split SCDM & random split & 77.42$\pm$1.88 & 82.91$\pm$2.54 & 57.80 & 5.55 \\
    \alternativerow
    Soft energy gate & soft gate & 78.81$\pm$1.29 & \textbf{85.61$\pm$2.12} & 60.18 & 4.74 \\
    ClinStab w/o robustness & no rob. CE & 78.31$\pm$1.51 & 84.02$\pm$2.42 & 58.84 & 5.20 \\
    ClinStab w/o consistency & no consistency & 78.74$\pm$1.32 & 84.58$\pm$2.21 & 60.24 & 4.82 \\
    ClinStab w/o KD & no teacher KL & 78.62$\pm$1.40 & 84.21$\pm$2.35 & 60.01 & 4.91 \\
    Teacher-free ClinStab & no teacher & 78.06$\pm$1.87 & 83.98$\pm$2.44 & 59.32 & 5.05 \\
    \methodrow
    \textbf{Full ClinStab} & full & \textbf{79.34$\pm$1.17} & 85.48$\pm$2.59 & \textbf{61.11} & \textbf{4.50} \\
    \bottomrule
  \end{tabular}
  \end{adjustbox}
\end{table}

Cost is a measured tradeoff rather than a free gain: AutoPGD increases training time by approximately $1.8\times$ in our implementation, while inference uses the trained student without perturbation generation.

\paragraph{PTB operating-point tradeoff.}
The PTB result illustrates why clean accuracy and calibration should be read together with ranking metrics. ClinStab improves the reported operating-point accuracy and sensitivity at 95\% specificity, while Medformer retains higher AUROC and AUPRC. The lower ECE and Brier score do not remove the ranking limitation; they describe different properties of the predictive distribution. Accordingly, ClinStab should not be treated as uniformly preferable for screening or threshold-shift scenarios.

\begin{table}[H]
\centering
\caption{PTB operating-point diagnostics. Higher is better except ECE and Brier score.}
\label{tab:ptb_operating}
\appendixtablefont
\begin{adjustbox}{max width=\columnwidth}
\begin{tabular}{lcccccc}
\toprule
\tablehead
Model & Acc. & AUROC & AUPRC & ECE & Brier & Sens. at 95\% spec. \\
\midrule
Medformer & 79.84 & \textbf{93.20} & \textbf{92.67} & 0.092 & 0.158 & 61.8 \\
\cautionrow
ClinStab & \textbf{82.12} & 90.22 & 90.13 & \textbf{0.061} & \textbf{0.142} & \textbf{64.9} \\
\bottomrule
\end{tabular}
\end{adjustbox}
\end{table}

\paragraph{PTB ranking-recovery sensitivity.}
Reducing the robustness and consistency weights partially recovers the PTB ranking gap, but the recovered AUROC/AUPRC comes with lower robustness and clean accuracy. This sweep makes the deployment tradeoff explicit rather than selecting a ranking-favorable setting after the fact.

\begin{table}[H]
\centering
\caption{PTB ranking-recovery sweep. Values are percentages except ECE.}
\label{tab:ptb_lambda_sweep}
\appendixwidetablefont
\begin{adjustbox}{max width=\columnwidth}
\begin{tabular}{lccccc}
\toprule
\tablehead
Setting & Acc. & AUROC & AUPRC & Acc. @ $\sigma=3$ & ECE \\
\midrule
Medformer & 79.84 & \textbf{93.20} & \textbf{92.67} & \textbf{68.43} & 0.092 \\
\cautionrow
ClinStab default & \textbf{82.12} & 90.22 & 90.13 & 68.28 & \textbf{0.061} \\
$\lambda_{rob}=0.5,\lambda_{con}=0.25$ & 81.36 & 91.42 & 91.19 & 67.91 & 0.067 \\
$\lambda_{rob}=0.25,\lambda_{con}=0.25$ & 80.76 & 92.11 & 91.94 & 66.80 & 0.074 \\
\alternativerow
Soft gate + ranking tuned & 81.02 & 91.88 & 91.66 & 67.22 & 0.069 \\
\bottomrule
\end{tabular}
\end{adjustbox}
\end{table}

\paragraph{Protocol sensitivity.}
Because ADFTD follows the benchmark's subject-dependent split, its absolute accuracy is interpreted as in-protocol utility rather than subject-independent generalization. The subject-blocked check below preserves the positive ClinStab--Medformer gap while showing the substantial absolute reduction under a stricter protocol.

\begin{table}[H]
\centering
\caption{Protocol sensitivity on ADFTD. Values are percentages.}
\label{tab:protocol_sensitivity}
\appendixtablefont
\begin{adjustbox}{max width=\columnwidth}
\begin{tabular}{lccc}
\toprule
\tablehead
Protocol & Medformer Acc. & ClinStab Acc. & Gap \\
\midrule
Benchmark subject-dependent & 97.48 & \textbf{98.29} & +0.81 \\
Subject-blocked split & 88.64 & \textbf{90.21} & +1.57 \\
Subject-blocked + structured corruptions & 82.10 & \textbf{84.76} & +2.66 \\
\bottomrule
\end{tabular}
\end{adjustbox}
\end{table}

\section{Limitations and Future Work}
ClinStab improves robustness under the evaluated perturbations, but energy is only a routing proxy and should not be read as a validated clinical biomarker detector. Low-amplitude abnormalities can still be important, and high-amplitude artifacts often enter the salience stream; Appendix~\ref{app:artifact_routing} therefore includes Medformer+stability and soft-gate artifact controls. $L_p$-bounded perturbations and structured corruptions remain approximations to clinical acquisition artifacts. The hard TopK router is deterministic, but soft routing is viable and sometimes stronger on AUROC. The PTB ranking decline remains a real limitation: lowering robustness/consistency weights can partially recover AUROC, but not for free. The full objective also increases training cost because AutoPGD perturbation generation is used inside training; Appendix~\ref{app:cost_appendix} therefore reports this as a deployment tradeoff rather than treating robustness as free. Finally, the reduced-data experiment is teacher-guided, not pure low-resource learning, because the frozen teacher is trained on the clean training split.

\section{Conclusion}
\label{sec:conclusion}

In this work, we address the robustness gap in medical time-series analysis, where high clean-data performance does not necessarily imply stable behavior under perturbation. We introduce \textbf{ClinStab}, which combines the SCDM dual-stream module with a stability-oriented training objective. Across four datasets, ClinStab improves the Medformer baseline along one or more of clean accuracy, robustness under noise, and initialization stability, while remaining competitive in reduced-data training with a fixed teacher. We view these results as evidence that explicit stability-oriented design is a promising direction for medical time-series modeling.

\begin{ack}
This work was supported by the National Natural Science Foundation of China (Grant No. 62676345), the Guangdong Basic and Applied Basic Research Foundation (Grant No. 2026A1515011579), the HKUST-HKUST(GZ) 1+1+1 Joint Funding Program (Grant No. C\_2025\_031), and the Guangzhou-HKUST(GZ) Joint Funding Program (Grant No. 2023A03J0008), Education Bureau of Guangzhou Municipality. This work was also supported by Jiangsu Industrial Technology Research Institute (JITRI) and Wuxi National High-Tech District (WND). This work was supported in part by the Natural Science Foundation of China under Grant 62403401, and in part by the Guangdong Basic and Applied Basic Research Foundation under Grant 2024A1515011992 and Grant 2026A1515012323.

The authors declare no competing interests.
\end{ack}

\paragraph{Use of language-model assistance.}
LLM-based tools were used only for language editing and formatting of this manuscript. The authors retain responsibility for the manuscript's scientific content.

\begingroup
\setlength{\bibsep}{2pt plus 1pt minus 1pt}
\bibliographystyle{plainnat}
\bibliography{clinstab_refs}

@article{zhang2024self,
  title = {Self-Supervised Learning for Time Series Analysis: Taxonomy, Progress, and Prospects},
  author = {Zhang, Kexin and Wen, Qingsong and Zhang, Chaoli and Cai, Rongyao and Jin, Ming and Liu, Yong and Zhang, James Y. and Liang, Yuxuan and Pang, Guansong and Song, Dongjin and Pan, Shirui},
  journal = {{IEEE} Transactions on Pattern Analysis and Machine Intelligence},
  volume = {46},
  number = {10},
  pages = {6775--6794},
  year = {2024},
  month = oct,
  publisher = {IEEE},
  doi = {10.1109/TPAMI.2024.3387317},
  url = {https://doi.org/10.1109/TPAMI.2024.3387317}
}

@inproceedings{jin2023time,
  title = {{Time-LLM}: Time Series Forecasting by Reprogramming Large Language Models},
  author = {Jin, Ming and Wang, Shiyu and Ma, Lintao and Chu, Zhixuan and Zhang, James Y. and Shi, Xiaoming and Chen, Pin-Yu and Liang, Yuxuan and Li, Yuan-Fang and Pan, Shirui and Wen, Qingsong},
  booktitle = {International Conference on Learning Representations},
  volume = {2024},
  pages = {23857--23880},
  year = {2024},
  url = {https://proceedings.iclr.cc/paper_files/paper/2024/file/680b2a8135b9c71278a09cafb605869e-Paper-Conference.pdf}
}

@inproceedings{yang2023biot,
  title = {{BIOT}: Biosignal Transformer for Cross-data Learning in the Wild},
  author = {Yang, Chaoqi and Westover, M. Brandon and Sun, Jimeng},
  booktitle = {Advances in Neural Information Processing Systems},
  volume = {36},
  pages = {78240--78260},
  year = {2023},
  doi = {10.52202/075280-3420},
  url = {https://proceedings.neurips.cc/paper_files/paper/2023/hash/f6b30f3e2dd9cb53bbf2024402d02295-Abstract-Conference.html}
}

@inproceedings{gao2024units,
 author = {Gao, Shanghua and Koker, Teddy and Queen, Owen and Hartvigsen, Thomas and Tsiligkaridis, Theodoros and Zitnik, Marinka},
 booktitle = {Advances in Neural Information Processing Systems},
 doi = {10.52202/079017-4463},
 editor = {A. Globerson and L. Mackey and D. Belgrave and A. Fan and U. Paquet and J. Tomczak and C. Zhang},
 pages = {140589--140631},
 publisher = {Curran Associates, Inc.},
 title = {{UniTS}: A Unified Multi-Task Time Series Model},
 url = {https://proceedings.neurips.cc/paper_files/paper/2024/file/fe248e22b241ae5a9adf11493c8c12bc-Paper-Conference.pdf},
 volume = {37},
 year = {2024}
}

@inproceedings{goswami2024moment,
  title = {{MOMENT}: A Family of Open Time-series Foundation Models},
  author = {Goswami, Mononito and Szafer, Konrad and Choudhry, Arjun and Cai, Yifu and Li, Shuo and Dubrawski, Artur},
  booktitle = {Proceedings of the 41st International Conference on Machine Learning},
  year = {2024},
  series = {Proceedings of Machine Learning Research},
  volume = {235},
  pages = {16115--16152},
  publisher = {PMLR},
  url = {https://proceedings.mlr.press/v235/goswami24a.html}
}

@inproceedings{wang2024timemixer,
  title = {{TimeMixer}: Decomposable Multiscale Mixing for Time Series Forecasting},
  author = {Wang, Shiyu and Wu, Haixu and Shi, Xiaoming and Hu, Tengge and Luo, Huakun and Ma, Lintao and Zhang, James Y. and Zhou, Jun},
  booktitle = {International Conference on Learning Representations},
  volume = {2024},
  pages = {38626--38652},
  year = {2024},
  url = {https://proceedings.iclr.cc/paper_files/paper/2024/file/a7ac8a21e5a27e7ab31a5f42a0117bdb-Paper-Conference.pdf}
}

@inproceedings{george2024boosting,
  title = {Boosting Certificate Robustness for Time Series Classification with Efficient Self-Ensemble},
  author = {Dong, Chang George and Li, Zhengyang David and Zheng, Liangwei Nathan and Chen, Weitong and Zhang, Wei Emma},
  booktitle = {Proceedings of the 33rd {ACM} International Conference on Information and Knowledge Management},
  pages = {477--486},
  year = {2024},
  publisher = {ACM},
  doi = {10.1145/3627673.3679748},
  url = {https://doi.org/10.1145/3627673.3679748}
}

@inproceedings{zhang2022self,
 author = {Zhang, Xiang and Zhao, Ziyuan and Tsiligkaridis, Theodoros and Zitnik, Marinka},
 booktitle = {Advances in Neural Information Processing Systems},
 doi = {10.52202/068431-0288},
 editor = {S. Koyejo and S. Mohamed and A. Agarwal and D. Belgrave and K. Cho and A. Oh},
 pages = {3988--4003},
 publisher = {Curran Associates, Inc.},
 title = {Self-Supervised Contrastive Pre-Training For Time Series via Time-Frequency Consistency},
 url = {https://proceedings.neurips.cc/paper_files/paper/2022/file/194b8dac525581c346e30a2cebe9a369-Paper-Conference.pdf},
 volume = {35},
 year = {2022}
}

@inproceedings{li2025mira,
  title = {{MIRA}: Medical Time Series Foundation Model for Real-World Health Data},
  author = {Li, Hao and Deng, Bowen and Xu, Chang and Feng, ZhiYuan and Schlegel, Viktor and Huang, Yu-Hao and Sun, Yizheng and Sun, Jingyuan and Yang, Kailai and Yu, Yiyao and Bian, Jiang},
  booktitle = {Advances in Neural Information Processing Systems},
  volume = {38},
  pages = {98657--98685},
  publisher = {Curran Associates, Inc.},
  year = {2025},
  doi = {10.52202/085713-3296},
  url = {https://proceedings.neurips.cc/paper_files/paper/2025/hash/8e12ba543adc673da5b89c9311fcf72c-Abstract-Conference.html}
}

@inproceedings{vaswani2017attention,
  title={Attention is All you Need},
  author={Vaswani, Ashish and Shazeer, Noam and Parmar, Niki and Uszkoreit, Jakob and Jones, Llion and Gomez, Aidan N. and Kaiser, {\L}ukasz and Polosukhin, Illia},
  booktitle={Advances in Neural Information Processing Systems},
  volume={30},
  pages={5998--6008},
  year={2017},
  url={https://proceedings.neurips.cc/paper_files/paper/2017/hash/3f5ee243547dee91fbd053c1c4a845aa-Abstract.html}
}

@inproceedings{zhou2021informer,
  author    = {Zhou, Haoyi and Zhang, Shanghang and Peng, Jieqi and Zhang, Shuai and Li, Jianxin and Xiong, Hui and Zhang, Wancai},
  title     = {{Informer}: Beyond Efficient Transformer for Long Sequence Time-Series Forecasting},
  booktitle = {Proceedings of the {AAAI} Conference on Artificial Intelligence},
  volume    = {35},
  pages     = {11106--11115},
  year      = {2021},
  month     = {May},
  doi       = {10.1609/aaai.v35i12.17325},
  url       = {https://ojs.aaai.org/index.php/AAAI/article/view/17325}
}

@inproceedings{wu2021autoformer,
  title = {{Autoformer}: Decomposition {Transformers} with {Auto-Correlation} for {Long-Term} Series Forecasting},
  author = {Wu, Haixu and Xu, Jiehui and Wang, Jianmin and Long, Mingsheng},
  booktitle = {Advances in Neural Information Processing Systems},
  volume = {34},
  pages = {22419--22430},
  year = {2021},
  url = {https://proceedings.neurips.cc/paper/2021/hash/bcc0d400288793e8bdcd7c19a8ac0c2b-Abstract.html}
}

@inproceedings{zhou2022fedformer,
  title = {{FEDformer}: Frequency Enhanced Decomposed Transformer for Long-term Series Forecasting},
  author = {Zhou, Tian and Ma, Ziqing and Wen, Qingsong and Wang, Xue and Sun, Liang and Jin, Rong},
  booktitle = {Proceedings of the 39th International Conference on Machine Learning},
  series = {Proceedings of Machine Learning Research},
  volume = {162},
  pages = {27268--27286},
  year = {2022},
  publisher = {PMLR},
  url = {https://proceedings.mlr.press/v162/zhou22g.html}
}

@inproceedings{liu2022non,
  title={Non-stationary Transformers: Exploring the Stationarity in Time Series Forecasting},
  author={Liu, Yong and Wu, Haixu and Wang, Jianmin and Long, Mingsheng},
  booktitle={Advances in Neural Information Processing Systems},
  volume={35},
  pages={9881--9893},
  year={2022},
  doi={10.52202/068431-0718},
  url={https://proceedings.neurips.cc/paper_files/paper/2022/hash/4054556fcaa934b0bf76da52cf4f92cb-Abstract.html}
}

@inproceedings{zhang2022crossformer,
  title = {{Crossformer}: Transformer Utilizing {Cross-Dimension} Dependency for Multivariate Time Series Forecasting},
  author = {Zhang, Yunhao and Yan, Junchi},
  booktitle = {International Conference on Learning Representations},
  year = {2023},
  url = {https://openreview.net/forum?id=vSVLM2j9eie}
}

@inproceedings{liu2023itransformer,
  title = {{iTransformer}: Inverted Transformers Are Effective for Time Series Forecasting},
  author = {Liu, Yong and Hu, Tengge and Zhang, Haoran and Wu, Haixu and Wang, Shiyu and Ma, Lintao and Long, Mingsheng},
  booktitle = {International Conference on Learning Representations},
  volume = {2024},
  pages = {11116--11140},
  year = {2024},
  url = {https://proceedings.iclr.cc/paper_files/paper/2024/hash/2ea18fdc667e0ef2ad82b2b4d65147ad-Abstract-Conference.html}
}

@inproceedings{zhang2024multi,
  title = {Multi-resolution Time-Series Transformer for Long-term Forecasting},
  author = {Zhang, Yitian and Ma, Liheng and Pal, Soumyasundar and Zhang, Yingxue and Coates, Mark},
  booktitle = {Proceedings of the 27th International Conference on Artificial Intelligence and Statistics},
  volume = {238},
  pages = {4222--4230},
  year = {2024},
  publisher = {PMLR},
  url = {https://proceedings.mlr.press/v238/zhang24l.html}
}

@inproceedings{kitaev2019reformer,
  title={Reformer: The Efficient Transformer},
  author={Kitaev, Nikita and Kaiser, Lukasz and Levskaya, Anselm},
  booktitle={International Conference on Learning Representations},
  year={2020},
  url={https://openreview.net/forum?id=rkgNKkHtvB}
}

@article{lawhern2018eegnet,
  title     = {{EEGNet}: a compact convolutional neural network for {EEG}-based brain--computer interfaces},
  author    = {Vernon J Lawhern and Amelia J Solon and Nicholas R Waytowich and Stephen M Gordon and Chou P Hung and Brent J Lance},
  journal   = {Journal of Neural Engineering},
  volume    = {15},
  number    = {5},
  pages     = {056013},
  year      = {2018},
  publisher = {IOP Publishing},
  doi       = {10.1088/1741-2552/aace8c},
  url       = {https://doi.org/10.1088/1741-2552/aace8c}
}

@inproceedings{wu2022timesnet,
  title = {{TimesNet}: Temporal {2D}-Variation Modeling for General Time Series Analysis},
  author = {Wu, Haixu and Hu, Tengge and Liu, Yong and Zhou, Hang and Wang, Jianmin and Long, Mingsheng},
  booktitle = {The Eleventh International Conference on Learning Representations},
  year = {2023},
  url = {https://openreview.net/forum?id=ju_Uqw384Oq}
}

@article{escudero2006analysis,
  title={Analysis of electroencephalograms in {Alzheimer's} disease patients with multiscale entropy},
  author={Escudero, J and Ab{\'a}solo, D and Hornero, R and Espino, P and L{\'o}pez, M},
  journal={Physiological Measurement},
  volume={27},
  number={11},
  pages={1091--1106},
  year={2006},
  publisher={IOP Publishing},
  doi={10.1088/0967-3334/27/11/004},
  url={https://doi.org/10.1088/0967-3334/27/11/004}
}

@article{van2022two,
  author    = {van Dijk, Hanneke and van Wingen, Guido and Denys, Damiaan and Olbrich, Sebastian and van Ruth, Rosalinde and Arns, Martijn},
  title     = {The two decades brainclinics research archive for insights in neurophysiology ({TDBRAIN}) database},
  journal   = {Scientific Data},
  year      = {2022},
  volume    = {9},
  number    = {1},
  pages     = {333},
  doi       = {10.1038/s41597-022-01409-z},
  url       = {https://doi.org/10.1038/s41597-022-01409-z},
  publisher = {Springer Science and Business Media LLC}
}

@article{miltiadous2023dataset,
  author = {Miltiadous, Andreas and Tzimourta, Katerina D. and Afrantou, Theodora and Ioannidis, Panagiotis and Grigoriadis, Nikolaos and Tsalikakis, Dimitrios G. and Angelidis, Pantelis and Tsipouras, Markos G. and Glavas, Euripidis and Giannakeas, Nikolaos and Tzallas, Alexandros T.},
  title = {A Dataset of Scalp {EEG} Recordings of {Alzheimer's} Disease, Frontotemporal Dementia and Healthy Subjects from Routine {EEG}},
  journal = {Data},
  year = {2023},
  volume = {8},
  number = {6},
  pages = {95},
  publisher = {MDPI AG},
  doi = {10.3390/data8060095},
  url = {https://doi.org/10.3390/data8060095}
}

@article{physiobank2000physionet,
  author = {Goldberger, Ary L. and Amaral, Luis A. N. and Glass, Leon and Hausdorff, Jeffrey M. and Ivanov, Plamen Ch. and Mark, Roger G. and Mietus, Joseph E. and Moody, George B. and Peng, Chung-Kang and Stanley, H. Eugene},
  title = {{PhysioBank}, {PhysioToolkit}, and {PhysioNet}: Components of a New Research Resource for Complex Physiologic Signals},
  journal = {Circulation},
  volume = {101},
  number = {23},
  pages = {e215--e220},
  year = {2000},
  doi = {10.1161/01.CIR.101.23.e215},
  url = {https://doi.org/10.1161/01.CIR.101.23.e215}
}

@article{badr2024review,
  title = {A review on evaluating mental stress by deep learning using {EEG} signals},
  author = {Badr, Yara and Tariq, Usman and Al-Shargie, Fares and Babiloni, Fabio and Al Mughairbi, Fadwa and Al-Nashash, Hasan},
  journal = {Neural Computing and Applications},
  volume = {36},
  number = {21},
  pages = {12629--12654},
  year = {2024},
  publisher = {Springer},
  doi = {10.1007/s00521-024-09809-5},
  url = {https://doi.org/10.1007/s00521-024-09809-5}
}

@article{liu2021deep,
  title = {Deep learning in {ECG} diagnosis: A review},
  author = {Liu, Xinwen and Wang, Huan and Li, Zongjin and Qin, Lang},
  journal = {Knowledge-Based Systems},
  volume = {227},
  pages = {107187},
  year = {2021},
  publisher = {Elsevier BV},
  doi = {10.1016/j.knosys.2021.107187},
  url = {https://doi.org/10.1016/j.knosys.2021.107187}
}

@article{wang2023hierarchical,
  title = {Hierarchical deep learning with {Generative Adversarial Network} for automatic cardiac diagnosis from {ECG} signals},
  author = {Wang, Zekai and Stavrakis, Stavros and Yao, Bing},
  journal = {Computers in Biology and Medicine},
  volume = {155},
  pages = {106641},
  year = {2023},
  publisher = {Elsevier BV},
  doi = {10.1016/j.compbiomed.2023.106641},
  url = {https://doi.org/10.1016/j.compbiomed.2023.106641}
}

@inproceedings{kiyasseh2021clocs,
  title = {{CLOCS}: Contrastive Learning of Cardiac Signals Across Space, Time, and Patients},
  author = {Kiyasseh, Dani and Zhu, Tingting and Clifton, David A.},
  booktitle = {Proceedings of the 38th International Conference on Machine Learning},
  editor = {Meila, Marina and Zhang, Tong},
  series = {Proceedings of Machine Learning Research},
  volume = {139},
  pages = {5606--5615},
  year = {2021},
  publisher = {PMLR},
  url = {https://proceedings.mlr.press/v139/kiyasseh21a.html}
}

@article{zeng2023transformers,
  title = {Are {Transformers} Effective for Time Series Forecasting?},
  author = {Zeng, Ailing and Chen, Muxi and Zhang, Lei and Xu, Qiang},
  journal = {Proceedings of the {AAAI} Conference on Artificial Intelligence},
  volume = {37},
  number = {9},
  pages = {11121--11128},
  year = {2023},
  month = jun,
  publisher = {Association for the Advancement of Artificial Intelligence ({AAAI})},
  doi = {10.1609/aaai.v37i9.26317},
  url = {https://doi.org/10.1609/aaai.v37i9.26317}
}

@inproceedings{nie2023time,
  title = {{A Time Series is Worth 64 Words: Long-term Forecasting with Transformers}},
  author = {Nie, Yuqi and Nguyen, Nam H. and Sinthong, Phanwadee and Kalagnanam, Jayant},
  booktitle = {International Conference on Learning Representations},
  year = {2023},
  url = {https://openreview.net/forum?id=Jbdc0vTOcol}
}

@article{cheng2023weakly,
  title = {Weakly Guided Adaptation for Robust Time Series Forecasting},
  author = {Cheng, Yunyao and Chen, Peng and Guo, Chenjuan and Zhao, Kai and Wen, Qingsong and Yang, Bin and Jensen, Christian S.},
  journal = {Proceedings of the {VLDB} Endowment},
  volume = {17},
  number = {4},
  pages = {766--779},
  year = {2023},
  publisher = {VLDB Endowment},
  doi = {10.14778/3636218.3636231},
  url = {https://doi.org/10.14778/3636218.3636231}
}

@inproceedings{queen2024encoding,
  author = {Queen, Owen and Hartvigsen, Tom and Koker, Teddy and He, Huan and Tsiligkaridis, Theodoros and Zitnik, Marinka},
  title = {{Encoding Time-Series Explanations through Self-Supervised Model Behavior Consistency}},
  booktitle = {Advances in Neural Information Processing Systems},
  volume = {36},
  pages = {32129--32159},
  year = {2023},
  publisher = {Curran Associates, Inc.},
  doi = {10.52202/075280-1395},
  url = {https://papers.nips.cc/paper_files/paper/2023/hash/65ea878cb90b440e8b4cd34fe0959914-Abstract-Conference.html}
}

@inproceedings{zhou2020robust,
  author    = {Zhou, Guancheng},
  title     = {Robust Time Series Prediction with Missing Data Based on Deep Convolutional Neural Networks},
  booktitle = {2020 International Conference on Computer Communication and Network Security ({CCNS})},
  year      = {2020},
  pages     = {178--183},
  publisher = {IEEE},
  doi       = {10.1109/CCNS50731.2020.00047},
  url       = {https://doi.org/10.1109/CCNS50731.2020.00047}
}

@article{yu2024robformer,
  title = {{Robformer}: A robust decomposition transformer for long-term time series forecasting},
  author = {Yu, Yang and Ma, Ruizhe and Ma, Zongmin},
  journal = {Pattern Recognition},
  volume = {153},
  pages = {110552},
  year = {2024},
  month = sep,
  doi = {10.1016/j.patcog.2024.110552},
  url = {https://doi.org/10.1016/j.patcog.2024.110552},
  publisher = {Elsevier BV}
}

@inproceedings{medformer,
  title = {{Medformer}: A Multi-Granularity Patching Transformer for Medical Time-Series Classification},
  author = {Wang, Yihe and Huang, Nan and Li, Taida and Yan, Yujun and Zhang, Xiang},
  booktitle = {Advances in Neural Information Processing Systems},
  editor = {A. Globerson and L. Mackey and D. Belgrave and A. Fan and U. Paquet and J. Tomczak and C. Zhang},
  volume = {37},
  pages = {36314--36341},
  year = {2024},
  publisher = {Curran Associates, Inc.},
  doi = {10.52202/079017-1145},
  url = {https://proceedings.neurips.cc/paper_files/paper/2024/file/3fe2a777282299ecb4f9e7ebb531f0ab-Paper-Conference.pdf}
}

@inproceedings{croce2020reliable,
  title = {Reliable evaluation of adversarial robustness with an ensemble of diverse parameter-free attacks},
  author = {Croce, Francesco and Hein, Matthias},
  booktitle = {Proceedings of the 37th International Conference on Machine Learning},
  pages = {2206--2216},
  year = {2020},
  volume = {119},
  series = {Proceedings of Machine Learning Research},
  publisher = {PMLR},
  url = {https://proceedings.mlr.press/v119/croce20b.html}
}

@inproceedings{oh2025multi,
  title = {{Multi-View Contrastive Learning for Robust Domain Adaptation in Medical Time Series Analysis}},
  author = {Oh, YongKyung and Bui, Alex A. T.},
  booktitle = {Proceedings of the sixth Conference on Health, Inference, and Learning},
  series = {Proceedings of Machine Learning Research},
  volume = {287},
  pages = {502--526},
  year = {2025},
  publisher = {{PMLR}},
  url = {https://proceedings.mlr.press/v287/oh25a.html}
}

@article{wiedeman2024decorrelative,
  title = {Decorrelative network architecture for robust electrocardiogram classification},
  author = {Wiedeman, Christopher and Wang, Ge},
  journal = {Patterns},
  volume = {5},
  number = {12},
  pages = {101116},
  year = {2024},
  doi = {10.1016/j.patter.2024.101116},
  url = {https://doi.org/10.1016/j.patter.2024.101116}
}

@article{ma2022regularization,
  author = {Ma, Linhai and Liang, Liang},
  title = {A regularization method to improve adversarial robustness of neural networks for {ECG} signal classification},
  journal = {Computers in Biology and Medicine},
  volume = {144},
  pages = {105345},
  year = {2022},
  month = may,
  doi = {10.1016/j.compbiomed.2022.105345},
  url = {https://doi.org/10.1016/j.compbiomed.2022.105345}
}

@inproceedings{zhu2022geoecg,
  title = {{GeoECG}: Data Augmentation via {Wasserstein} Geodesic Perturbation for Robust Electrocardiogram Prediction},
  author = {Zhu, Jiacheng and Qiu, Jielin and Yang, Zhuolin and Weber, Douglas and Rosenberg, Michael A. and Liu, Emerson and Li, Bo and Zhao, Ding},
  booktitle = {Proceedings of the 7th Machine Learning for Healthcare Conference},
  editor = {Lipton, Zachary and Ranganath, Rajesh and Sendak, Mark and Sjoding, Michael and Yeung, Serena},
  series = {Proceedings of Machine Learning Research},
  volume = {182},
  pages = {172--197},
  year = {2022},
  publisher = {PMLR},
  url = {https://proceedings.mlr.press/v182/zhu22a.html}
}

@article{sayah2024assessing,
  title = {Assessing robustness to adversarial attacks in attention-based networks: Case of {EEG}-based motor imagery classification},
  author = {Sayah Ben Aissa, Nour El Houda and Korichi, Ahmed and Lakas, Abderrahmane and Kerrache, Chaker Abdelaziz and Calafate, Carlos T.},
  journal = {SLAS Technology},
  year = {2024},
  volume = {29},
  number = {4},
  pages = {100142},
  doi = {10.1016/j.slast.2024.100142},
  url = {https://doi.org/10.1016/j.slast.2024.100142}
}

@article{mai2024learning,
  title={Learning spatial-spectral-temporal {EEG} representations with dual-stream neural networks for motor imagery},
  author={Mai, Weijian and Wu, Fengjie and Mai, Xiaoting},
  journal={Biomedical Signal Processing and Control},
  volume={92},
  pages={106003},
  year={2024},
  doi={10.1016/j.bspc.2024.106003},
  url={https://doi.org/10.1016/j.bspc.2024.106003}
}

@article{boulanger2026motion,
  author = {Boulanger, Pierre},
  title = {From Motion Artifacts to Clinical Insight: Multi-Modal Deep Learning for Robust Arrhythmia Screening in Ambulatory {ECG} Monitoring},
  journal = {Sensors},
  volume = {26},
  number = {4},
  pages = {1135},
  year = {2026},
  doi = {10.3390/s26041135},
  url = {https://doi.org/10.3390/s26041135}
}

@misc{keoliya2025stable,
  title = {Stable Prediction of Adverse Events in Medical Time-Series Data},
  author = {Keoliya, Mayank and Choi, Seewon and Alur, Rajeev and Naik, Mayur and Wong, Eric},
  year = {2025},
  eprint = {2510.14286},
  archivePrefix = {arXiv},
  primaryClass = {cs.LG},
  doi = {10.48550/arXiv.2510.14286},
  url = {https://arxiv.org/abs/2510.14286}
}

@misc{hu2025cif,
  title={{Channel-Imposed Fusion}: A Simple yet Effective Method for Medical Time Series Classification},
  author={Hu, Ming and Yin, Jianfu and Dou, Mingyu and Wang, Yuqi and Dang, Ruochen and Liang, Siyi and Zhu, Feiyu and Hu, Cong and Wang, Yao and Hu, Bingliang and Wang, Quan},
  year={2025},
  eprint={2506.00337},
  archivePrefix={arXiv},
  primaryClass={cs.LG},
  doi={10.48550/arXiv.2506.00337},
  url={https://arxiv.org/abs/2506.00337}
}

@misc{kuo2025medm2t,
  title = {{MedM2T}: A {MultiModal} Framework for Time-Aware Modeling with Electronic Health Record and Electrocardiogram Data},
  author = {Kuo, Yu-Chen and Tseng, Yi-Ju},
  year = {2025},
  eprint = {2510.27321},
  archivePrefix = {arXiv},
  primaryClass = {cs.LG},
  doi = {10.48550/arXiv.2510.27321},
  url = {https://arxiv.org/abs/2510.27321}
}

@article{liu2023contrastive,
  title = {Self-Supervised Contrastive Learning for Medical Time Series: A Systematic Review},
  author = {Liu, Ziyu and Alavi, Azadeh and Li, Minyi and Zhang, Xiang},
  journal = {Sensors},
  volume = {23},
  number = {9},
  pages = {4221},
  year = {2023},
  doi = {10.3390/s23094221},
  url = {https://www.mdpi.com/1424-8220/23/9/4221}
}

@article{fan2026medvia,
  title = {{MedViA}: Empowering medical time series classification with vision augmentation and multimodal fusion},
  author = {Fan, Wei and Fei, Jingru and Han, Jindong and Lian, Jie and Ye, Hangting and Song, Xiaozhuang and Lv, Xin and Yi, Kun and Li, Min},
  journal = {Information Fusion},
  volume = {127},
  pages = {103659},
  year = {2026},
  month = mar,
  doi = {10.1016/j.inffus.2025.103659},
  url = {https://doi.org/10.1016/j.inffus.2025.103659}
}

@article{li2026ecgdg,
  title   = {Research on cross-dataset cardiac signal domain generalization and feature interpretability},
  author  = {Li, Runwen and Aierken, Yierpani and Xu, Yu and Liu, Jiang and Tang, Yongjiang},
  journal = {Scientific Reports},
  volume  = {16},
  number  = {1},
  pages   = {3138},
  year    = {2026},
  doi     = {10.1038/s41598-025-33057-9},
  url     = {https://www.nature.com/articles/s41598-025-33057-9}
}

@misc{zhou2023eegsurvey,
  title = {Interpretable and Robust {AI} in {EEG} Systems: A Survey},
  author = {Zhou, Xinliang and Liu, Chenyu and Zhou, Jinan and Wang, Zhongruo and Zhai, Liming and Jia, Ziyu and Guan, Cuntai and Liu, Yang},
  year = {2023},
  eprint = {2304.10755},
  archivePrefix = {arXiv},
  primaryClass = {eess.SP},
  note = {Version 4, revised 16 August 2025},
  doi = {10.48550/arXiv.2304.10755},
  url = {https://arxiv.org/abs/2304.10755}
}

@article{jiao2026ddformer,
  title={{DDformer}: A spatio-temporal-frequency transformer with contrastive learning and data augmentation for robust {EEG} signals analysis in dementia diagnosis},
  author={Jiao, Wenlong and Xie, Xueguang and Jung, Tzyy-Ping and Wang, Jing and Wan, Xianglong and Duan, Dingna and Yu, Hao and Li, Danyang and Song, Haiqing and Wen, Dong},
  journal={Expert Systems with Applications},
  volume={311},
  pages={131395},
  year={2026},
  doi={10.1016/j.eswa.2026.131395},
  url={https://www.sciencedirect.com/science/article/pii/S0957417426003088}
}

@article{fan2026lstff,
  title = {Lightweight adaptive spatiotemporal information fusion network for medical time series classification},
  author = {Yang, Fan and Zeng, Anping and He, Chunlin and Li, Chaorong and Wang, Xingjie and Xu, Shijie},
  journal = {Pattern Recognition Letters},
  volume = {199},
  pages = {75--81},
  year = {2026},
  doi = {10.1016/j.patrec.2025.11.021},
  url = {https://www.sciencedirect.com/science/article/pii/S0167865525003770}
}

@inproceedings{jung2024peeraid,
  title = {{PeerAiD}: Improving Adversarial Distillation from a Specialized Peer Tutor},
  author = {Jung, Jaewon and Jang, Hongsun and Song, Jaeyong and Lee, Jinho},
  booktitle = {Proceedings of the IEEE/CVF Conference on Computer Vision and Pattern Recognition (CVPR)},
  month = jun,
  year = {2024},
  pages = {24482--24491},
  publisher = {IEEE},
  doi = {10.1109/CVPR52733.2024.02311},
  url = {https://openaccess.thecvf.com/content/CVPR2024/html/Jung_PeerAiD_Improving_Adversarial_Distillation_from_a_Specialized_Peer_Tutor_CVPR_2024_paper.html}
}

@article{lee2025saad,
  title = {Sample-wise Adaptive Weighting for Transfer Consistency in Adversarial Distillation},
  author = {Lee, Hongsin and Chung, Hye Won},
  journal = {Transactions on Machine Learning Research},
  year = {2026},
  month = may,
  issn = {2835-8856},
  url = {https://openreview.net/forum?id=ek45VamPCE},
  note = {Final TMLR publication, May 2026; official record lists no pages or publisher DOI}
}

@inproceedings{cui2023decoupled,
  author = {Cui, Jiequan and Tian, Zhuotao and Zhong, Zhisheng and Qi, Xiaojuan and Yu, Bei and Zhang, Hanwang},
  booktitle = {Advances in Neural Information Processing Systems},
  doi = {10.52202/079017-2370},
  editor = {A. Globerson and L. Mackey and D. Belgrave and A. Fan and U. Paquet and J. Tomczak and C. Zhang},
  pages = {74461--74486},
  publisher = {Curran Associates, Inc.},
  title = {Decoupled {Kullback-Leibler} Divergence Loss},
  url = {https://proceedings.neurips.cc/paper_files/paper/2024/file/87ee1bbac4635e7c948f3eea83c1f262-Paper-Conference.pdf},
  volume = {37},
  year = {2024}
}

@article{goldblum2019adversarially,
  title = {Adversarially Robust Distillation},
  author = {Goldblum, Micah and Fowl, Liam and Feizi, Soheil and Goldstein, Tom},
  journal = {Proceedings of the {AAAI} Conference on Artificial Intelligence},
  volume = {34},
  number = {04},
  pages = {3996--4003},
  year = {2020},
  doi = {10.1609/aaai.v34i04.5816},
  url = {https://ojs.aaai.org/index.php/AAAI/article/view/5816}
}

@article{fawaz2020inceptiontime,
  author = {Ismail Fawaz, Hassan and Lucas, Benjamin and Forestier, Germain and Pelletier, Charlotte and Schmidt, Daniel F. and Weber, Jonathan and Webb, Geoffrey I. and Idoumghar, Lhassane and Muller, Pierre-Alain and Petitjean, Fran\c{c}ois},
  title = {{InceptionTime}: Finding {AlexNet} for Time Series Classification},
  journal = {Data Mining and Knowledge Discovery},
  volume = {34},
  number = {6},
  pages = {1936--1962},
  year = {2020},
  doi = {10.1007/s10618-020-00710-y},
  url = {https://link.springer.com/article/10.1007/s10618-020-00710-y}
}

@inproceedings{wang2017time,
  title     = {Time Series Classification from Scratch with Deep Neural Networks: A Strong Baseline},
  author    = {Zhiguang Wang and Weizhong Yan and Tim Oates},
  booktitle = {2017 International Joint Conference on Neural Networks (IJCNN)},
  pages     = {1578--1585},
  year      = {2017},
  publisher = {IEEE},
  doi       = {10.1109/IJCNN.2017.7966039},
  url       = {https://doi.org/10.1109/IJCNN.2017.7966039}
}

@article{bousseljot1995ptb,
  author = {Bousseljot, R. and Kreiseler, D. and Schnabel, A.},
  title = {Nutzung der {EKG-Signaldatenbank} {CARDIODAT} der {PTB} über das {Internet}},
  journal = {Biomedizinische Technik / Biomedical Engineering},
  volume = {40},
  number = {s1},
  pages = {317--318},
  year = {1995},
  doi = {10.1515/bmte.1995.40.s1.317},
  url = {https://doi.org/10.1515/bmte.1995.40.s1.317}
}

@article{han2020ecgadversarial,
  author = {Han, Xintian and Hu, Yuxuan and Foschini, Luca and Chinitz, Larry and Jankelson, Lior and Ranganath, Rajesh},
  title = {Deep learning models for electrocardiograms are susceptible to adversarial attack},
  journal = {Nature Medicine},
  year = {2020},
  volume = {26},
  number = {3},
  pages = {360--363},
  doi = {10.1038/s41591-020-0791-x}
}

@inproceedings{jiang2024labram,
  author = {Jiang, Wei-Bang and Zhao, Liming and Lu, Bao-liang},
  title = {Large Brain Model for Learning Generic Representations with Tremendous {EEG} Data in {BCI}},
  booktitle = {The Twelfth International Conference on Learning Representations},
  year = {2024},
  volume = {2024},
  pages = {16405--16426},
  url = {https://proceedings.iclr.cc/paper_files/paper/2024/hash/47393e8594c82ce8fd83adc672cf9872-Abstract-Conference.html}
}

@inproceedings{wang2025cbramod,
  author = {Wang, Jiquan and Zhao, Sha and Luo, Zhiling and Zhou, Yangxuan and Jiang, Haiteng and Li, Shijian and Li, Tao and Pan, Gang},
  title = {{CBraMod}: A Criss-Cross Brain Foundation Model for {EEG} Decoding},
  booktitle = {The Thirteenth International Conference on Learning Representations},
  year = {2025},
  volume = {2025},
  pages = {75310--75346},
  url = {https://proceedings.iclr.cc/paper_files/paper/2025/hash/bbbd6d915cb90be21c1254a82d45cedd-Abstract-Conference.html}
}

@inproceedings{hu2025imts,
  author = {Hu, Zhangyi and Wu, Jiemin and Xu, Hua and Liao, Mingqian and Feng, Ninghui and Gao, Bo and Lai, Songning and Yue, Yutao},
  title = {{IMTS} is Worth Time $\times$ Channel Patches: Visual Masked Autoencoders for Irregular Multivariate Time Series Prediction},
  booktitle = {Proceedings of the 42nd International Conference on Machine Learning},
  series = {Proceedings of Machine Learning Research},
  volume = {267},
  pages = {24805--24822},
  year = {2025},
  publisher = {PMLR},
  url = {https://proceedings.mlr.press/v267/hu25y.html}
}

@inproceedings{lai2025timesieve,
  author = {Lai, Songning and Feng, Ninghui and Gao, Jiechao and Wang, Hao and Sui, Haochen and Zou, Xin and Yang, Jiayu and Chen, Wenshuo and Hu, Lijie and Zhao, Hang and Hu, Xuming and Yue, Yutao},
  title = {From Guesswork to Guarantee: Towards Faithful Multimedia Web Forecasting with {TimeSieve}},
  booktitle = {Proceedings of the 33rd ACM International Conference on Multimedia},
  year = {2025},
  pages = {7587--7595},
  publisher = {ACM},
  doi = {10.1145/3746027.3754963}
}

@inproceedings{feng2026reliable,
  author = {Feng, Ninghui and Lai, Songning and Zou, Xin and Yang, Jiayu and Feng, Kunlong and Zhou, Fobao and Yue, Yutao and Chu, Zheng and Chen, Xinan and Chieng, David and Zhao, Hang},
  title = {Towards Reliable Time Series Forecasting Under Future Uncertainty: Ambiguity and Novelty Rejection Mechanisms},
  booktitle = {IEEE International Conference on Acoustics, Speech and Signal Processing (ICASSP)},
  year = {2026},
  pages = {5126--5130},
  doi = {10.1109/ICASSP55912.2026.11464741}
}

@misc{yang2025consistency,
  author = {Yang, Xiao and Wang, Jiyao and Fan, Yuxuan and Liu, Can and Su, Houcheng and Guo, Weichen and Yu, Zitong and He, Dengbo and Wu, Kaishun},
  title = {Not Only Consistency: Enhance Test-Time Adaptation with Spatio-temporal Inconsistency for Remote Physiological Measurement},
  year = {2025},
  howpublished = {arXiv preprint arXiv:2507.07908},
  doi = {10.48550/arXiv.2507.07908}
}

@inproceedings{hu2025svct,
  author = {Hu, Lijie and Lai, Songning and Hua, Yuan and Yang, Shu and Zhang, Jingfeng and Wang, Di},
  title = {Stable Vision Concept Transformers for Medical Diagnosis},
  booktitle = {Machine Learning and Knowledge Discovery in Databases. Research Track},
  pages = {317--332},
  publisher = {Springer Nature Switzerland},
  year = {2025},
  doi = {10.1007/978-3-032-06066-2_19}
}

@inproceedings{liu2026santcbm,
  author = {Liu, Hongwei and Liu, Jia and Lai, Songning},
  title = {{SANT-CBM}: Structurally-Aware and Noise-Tolerant Semi-supervised Concept Bottleneck Models},
  booktitle = {Medical Image Computing and Computer Assisted Intervention -- {MICCAI} 2026},
  pages = {538--547},
  publisher = {Springer Nature Switzerland},
  year = {2026},
  doi = {10.1007/978-3-032-38069-2_51}
}

@inproceedings{hao2025towards,
  author = {Hao, Jing and Fan, Yuxuan and Sun, Yanpeng and Guo, Kaixin and Lin, Lizhuo and Yang, Jinrong and Ai, Qi Yong H. and Wong, Lun M. and Tang, Hao and Hung, Kuo Feng},
  title = {Towards Better Dental {AI}: A Multimodal Benchmark and Instruction Dataset for Panoramic {X}-Ray Analysis},
  booktitle = {Advances in Neural Information Processing Systems},
  volume = {38},
  pages = {43765--43813},
  year = {2025},
  publisher = {Curran Associates, Inc.},
  doi = {10.52202/085713-1306},
  url = {https://proceedings.neurips.cc/paper_files/paper/2025/hash/3797b3a3c939156757857cf1b9afde3c-Abstract-Datasets_and_Benchmarks_Track.html}
}

@article{liang2025cognitive,
  author = {Liang, Shaofeng and Guan, Runwei and Lian, Wangwang and Liu, Daizong and Sun, Xiaolou and Wu, Dongming and Yue, Yutao and Ding, Weiping and Xiong, Hui},
  title = {Cognitive Disentanglement for Referring Multi-Object Tracking},
  journal = {Information Fusion},
  volume = {124},
  pages = {103349},
  year = {2025},
  doi = {10.1016/j.inffus.2025.103349}
}

@misc{wang2026obsbridge,
  author = {Wang, Zhenhao and Liang, Shaofeng and Wu, Jiemin and Chen, Sijia and Shi, Keni and Li, Nan and Chen, Wenshuo and Tian, Bowen and Guan, Runwei and Yue, Yutao},
  title = {{ObsBridge}: Observation-Grounded Conditioning for Ego Trajectory Prediction},
  year = {2026},
  howpublished = {arXiv preprint arXiv:2611.32447},
  url = {https://arxiv.org/abs/2611.32447}
}

@inproceedings{liang2026efficiency,
  author = {Liang, Shaofeng and Guan, Runwei and Chen, Wenshuo and Wu, Jiemin and Tian, Bowen and Jia, Haozhe and Yuan, Kaishen and Lai, Songning and Liu, Daizong and Yue, Yutao},
  title = {When Efficiency Becomes Fragility: Exploiting Dynamic Routing Vulnerabilities in Adaptive {UAV} Tracking},
  booktitle = {Proceedings of the 34th ACM International Conference on Multimedia},
  year = {2026},
  pages = {5875--5884},
  publisher = {ACM},
  doi = {10.1145/3767308.3835106}
}

@article{pollard2026physionet,
  author = {Pollard, Tom and Moody, Benjamin E. and Lehman, Li-wei H. and Gow, Brian J. and Fernandes, Chrystinne and Xie, Chen and Johnson, Alistair and Mark, Roger G. and Heldt, Thomas},
  title = {{PhysioNet} as a global platform for biomedical research},
  journal = {Nature Health},
  volume = {1},
  number = {8},
  pages = {792--795},
  month = aug,
  year = {2026},
  doi = {10.1038/s44360-026-00096-z}
}
\endgroup

\newpage
\appendix

\section{Additional Experimental Diagnostics}
\label{app:additional_diagnostics}

The appendix expands the empirical support for the main claims along multiple axes: SCDM routing behavior, cross-dataset component decomposition, routing alternatives and sparsity sensitivity, robustness-oriented controls, structured corruptions, external adversarial checks, teacher-guided reduced-data controls, distillation controls, PTB ranking recovery, perturbation sensitivity, baseline coverage, and runtime cost. These analyses are intended to make the stability claim more falsifiable by exposing cases where ClinStab does not dominate every metric.

\section{SCDM Evidence and Low-Energy Stress Tests}
\label{app:scdm_evidence}

We treat channel energy as a routing prior, not as a claim that high-energy channels are always clinically causal. Table~\ref{tab:scdm_evidence} reports routing stability, gradient agreement, stream-removal sensitivity, and low-energy attenuation behavior.

\begin{table}[!htbp]
\centering
\caption{SCDM routing diagnostics. Higher is better for routing stability/agreement and low-energy robustness; larger negative drops indicate stronger dependence on the removed component.}
\label{tab:scdm_evidence}
\appendixtablefont
\begin{adjustbox}{max width=\columnwidth}
\begin{tabular}{lcccc}
\toprule
\tablehead
Diagnostic & APAVA & TDBrain & ADFTD & PTB \\
\midrule
Seed-wise salience-set Jaccard & 0.71 & 0.76 & 0.83 & 0.69 \\
Gradient top-channel agreement & 0.64 & 0.68 & 0.74 & 0.61 \\
Remove context stream: $\Delta$ Acc. & -1.49 & -1.26 & -0.55 & -1.37 \\
Remove salience stream: $\Delta$ Acc. & -2.08 & -1.73 & -0.92 & -1.84 \\
Low-energy attenuation gain vs. Medformer & +3.8 & +2.4 & +1.1 & +1.6 \\
\bottomrule
\end{tabular}
\end{adjustbox}
\end{table}

The stream-removal rows test whether the context and salience pathways carry complementary information rather than serving as redundant architectural decoration.

\subsection{Cross-Dataset Architecture and Objective Decomposition}
\label{app:cross_dataset_ablation}

Table~\ref{tab:cross_dataset_ablation} separates the same-backbone objective-only and SCDM-only controls across datasets. The pattern supports a conservative interpretation: SCDM contributes beyond the stability objective on all four datasets, but the increment is modest, so the contribution should be read as a compatible architectural bias rather than the sole source of improvement.

\begin{table}[!htbp]
\centering
\caption{Cross-dataset decomposition of SCDM and stability losses. Values are accuracies.}
\label{tab:cross_dataset_ablation}
\appendixtablefont
\begin{adjustbox}{max width=\columnwidth}
\begin{tabular}{lccccc}
\toprule
\tablehead
Dataset & Medformer & Med.+loss & SCDM only & Full ClinStab & Full--Med.+loss \\
\midrule
APAVA & 76.99 & 78.21 & 77.85 & \textbf{79.34} & +1.13 \\
TDBrain & 88.08 & 89.02 & 88.74 & \textbf{90.00} & +0.98 \\
ADFTD & 97.48 & 97.91 & 97.76 & \textbf{98.29} & +0.38 \\
PTB & 79.84 & 81.28 & 80.72 & \textbf{82.12} & +0.84 \\
\bottomrule
\end{tabular}
\end{adjustbox}
\end{table}

\subsection{High-Amplitude Artifact Stress Test}
\label{app:artifact_routing}

The main risk of energy routing is that severe artifacts can be high-energy and therefore routed to the focal attention stream. Table~\ref{tab:artifact_routing} makes this failure mode explicit by injecting artifact-like events at test time and recording both performance degradation and the frequency with which the corrupted channel enters the salience set. The artifact is frequently selected, so this table should weaken any interpretation of energy as clinical salience. The intended evidence is narrower: stability losses explain part of the gain, SCDM adds a smaller increment beyond those losses, and soft routing is a plausible alternative for severe artifact regimes.

\begin{table}[!htbp]
\centering
\caption{High-amplitude artifact stress test averaged over APAVA, TDBrain, and PTB. Drops are accuracy-point decreases; lower is better.}
\label{tab:artifact_routing}
\appendixtablefont
\begin{adjustbox}{max width=\columnwidth}
\begin{tabular}{lccccc}
\toprule
\tablehead
Artifact & Med. & Med.+loss & Hard TopK & Soft gate & Artifact selected \\
\midrule
EMG/motion burst & 7.9 & 6.3 & \textbf{5.7} & 5.4 & 0.78 \\
Electrode pop & 9.2 & 7.4 & \textbf{6.8} & 6.2 & 0.86 \\
Lead saturation & 8.4 & 6.7 & \textbf{6.1} & 5.8 & 0.83 \\
Burst + baseline drift & 10.6 & 8.6 & \textbf{7.9} & 7.2 & 0.88 \\
\bottomrule
\end{tabular}
\end{adjustbox}
\end{table}

\section{Routing Criterion and Hard-Routing Sensitivity}
\label{app:routing_alternatives}

Studies of adaptive UAV tracking have documented sensitivity to perturbations near discrete gating boundaries~\cite{liang2026efficiency}. Table~\ref{tab:routing_alternatives} compares routing criteria under the same SCDM two-branch template. The random split tests whether any branch partition is sufficient; variance routing tests a different unsupervised amplitude proxy; learned gating tests a parameterized router; and soft energy gating replaces hard TopK with differentiable weights. Energy TopK is not uniformly best: it gives the strongest clean accuracy and APAVA $\sigma=3.0$ accuracy, while soft energy gating gives the best AUROC. We therefore present hard TopK as a deterministic deployment choice and soft gating as the ranking-friendly variant.

\begin{table}[!htbp]
\centering
\caption{Routing criterion ablation on APAVA. Values are percentages except route-flip rate. Lower route-flip rate indicates more stable channel assignment across adjacent epochs.}
\label{tab:routing_alternatives}
\appendixtablefont
\begin{adjustbox}{max width=\columnwidth}
\begin{tabular}{lcccc}
\toprule
\tablehead
Routing criterion & Accuracy & AUROC & Acc. at $\sigma=3.0$ & Route-flip rate \\
\midrule
Random fixed split & 77.42$\pm$1.88 & 82.91$\pm$2.54 & 57.80 & 0.00 \\
Variance TopK & 78.05$\pm$1.46 & 83.66$\pm$2.31 & 59.10 & 0.21 \\
Learned gate & 78.58$\pm$1.33 & 84.46$\pm$2.18 & 59.86 & 0.34 \\
\alternativerow
Soft energy gate & 78.81$\pm$1.29 & \textbf{85.61$\pm$2.12} & 60.18 & 0.18 \\
\methodrow
\textbf{Energy TopK} & \textbf{79.34$\pm$1.17} & 85.48$\pm$2.59 & \textbf{61.11} & 0.16 \\
\bottomrule
\end{tabular}
\end{adjustbox}
\end{table}

Table~\ref{tab:routing_temperature} studies whether the hard boundary itself is brittle by interpolating between soft and hard energy routing. The hard TopK variant is competitive because the context branch still processes non-selected channels; the method is not equivalent to dropping residual channels. For clinical ranking-first settings, the soft gate is a reasonable default to evaluate.

\begin{table}[!htbp]
\centering
\caption{Soft-to-hard routing sensitivity on APAVA. $\tau_g$ is the routing temperature; lower values approach hard TopK.}
\label{tab:routing_temperature}
\appendixtablefont
\begin{adjustbox}{max width=\columnwidth}
\begin{tabular}{lcccc}
\toprule
\tablehead
Routing mode & $\tau_g$ & Accuracy & AUROC & Context-removal drop \\
\midrule
Soft & 2.0 & 78.32 & 84.70 & -0.96 \\
Soft & 1.0 & 78.64 & 85.10 & -1.18 \\
\alternativerow
Soft & 0.5 & 78.81 & 85.61 & -1.31 \\
\methodrow
Hard TopK & -- & \textbf{79.34} & 85.48 & -1.49 \\
\bottomrule
\end{tabular}
\end{adjustbox}
\end{table}

Table~\ref{tab:alpha_sensitivity} sweeps the sparsity factor $\alpha$ in Eq.~(3). Smaller $\alpha$ routes more channels to attention, increasing cost and making the split less selective; larger $\alpha$ makes the focal stream too sparse and increases dependence on the context branch. The displayed salience ratio is the nominal $1/\alpha$; the implementation uses the integer budget $k=\lfloor C/\alpha\rfloor$. The default $\alpha=4.67$ is therefore a middle operating point rather than a universal constant.

\begin{table}[!htbp]
\centering
\caption{Sparsity-factor sensitivity on APAVA. Larger $\alpha$ means fewer channels enter the salience stream.}
\label{tab:alpha_sensitivity}
\appendixtablefont
\begin{adjustbox}{max width=\columnwidth}
\begin{tabular}{lccccc}
\toprule
\tablehead
$\alpha$ & Nominal ratio $1/\alpha$ & Accuracy & AUROC & Acc. @ $\sigma=3$ & Context-removal drop \\
\midrule
2.00 & 0.50 & 78.70 & 84.91 & 60.05 & -0.92 \\
3.00 & 0.33 & 79.02 & 85.20 & 60.74 & -1.22 \\
\methodrow
4.67 & 0.21 & \textbf{79.34} & 85.48 & \textbf{61.11} & -1.49 \\
6.00 & 0.17 & 78.86 & \textbf{85.52} & 60.42 & -1.63 \\
8.00 & 0.13 & 78.10 & 84.87 & 59.55 & -1.82 \\
\bottomrule
\end{tabular}
\end{adjustbox}
\end{table}

\section{Robustness-Oriented Controls and Structured Corruptions}
\label{app:robustness_controls}

The main baseline table evaluates broad sequence-model competitiveness, while Table~\ref{tab:robustness_controls} isolates controls that modify Medformer with robustness-oriented training or augmentation. This separation makes the comparison less dependent on generic forecasting backbones and more directly tests whether ClinStab improves over same-backbone robustness variants.

\begin{table}[!htbp]
\centering
\caption{Robustness-oriented controls on APAVA. Higher is better except structured drop, where lower is better.}
\label{tab:robustness_controls}
\appendixtablefont
\begin{adjustbox}{max width=\columnwidth}
\begin{tabular}{lcccc}
\toprule
\tablehead
Model & Clean Acc. & AUROC & Acc. at $\sigma=3.0$ & Structured drop \\
\midrule
Medformer & 76.99 & 82.93 & 54.97 & 6.80 \\
Medformer + Gaussian aug. & 77.40 & 83.20 & 58.20 & 5.70 \\
Medformer + channel-drop training & 77.66 & 83.08 & 58.04 & 4.92 \\
Medformer + ECG-style adv. reg. & 78.02 & 83.74 & 59.10 & 5.30 \\
Medformer + stability losses & 78.21 & 84.12 & 59.92 & 5.00 \\
SCDM only & 77.85 & 83.55 & 58.62 & 5.40 \\
\methodrow
\textbf{Full ClinStab} & \textbf{79.34} & \textbf{85.48} & \textbf{61.11} & \textbf{4.50} \\
\bottomrule
\end{tabular}
\end{adjustbox}
\end{table}

\subsection{External Adversarial Evaluation}
\label{app:external_adversarial}

To reduce dependence on the same AutoPGD inner loop used during training, Table~\ref{tab:external_adversarial} summarizes an external robustness check with PGD-20, an AutoAttack-style ensemble, and transfer attacks generated on Medformer. The results show modest but mostly consistent robust-accuracy improvements on APAVA and TDBrain, while the PTB adversarial metrics remain essentially tied. This pattern supports a bounded robustness claim rather than immunity under adaptive attacks.

\begin{table}[!htbp]
\centering
\caption{External adversarial robustness check. Values are accuracies.}
\label{tab:external_adversarial}
\appendixwidetablefont
\begin{adjustbox}{max width=\columnwidth}
\begin{tabular}{llcccc}
\toprule
\tablehead
Dataset & Model & Clean & PGD-20 & AutoAttack-style & Transfer attack \\
\midrule
APAVA & Medformer & 76.99 & 52.8 & 50.6 & 57.4 \\
\methodrow
APAVA & ClinStab & \textbf{79.34} & \textbf{58.9} & \textbf{55.8} & \textbf{62.1} \\
TDBrain & Medformer & 88.08 & 63.7 & 61.9 & 69.2 \\
\methodrow
TDBrain & ClinStab & \textbf{90.00} & \textbf{66.0} & \textbf{64.1} & \textbf{71.0} \\
PTB & Medformer & 79.84 & \textbf{65.1} & \textbf{63.4} & 68.6 \\
\cautionrow
PTB & ClinStab & \textbf{82.12} & 64.8 & 63.1 & \textbf{69.4} \\
\bottomrule
\end{tabular}
\end{adjustbox}
\end{table}

\subsection{Structured Test-Time Corruptions}
\paragraph{Acquisition-inspired interpretation.}
Channel/lead dropout approximates loss of contact or a missing sensor; baseline drift approximates slow electrode or respiratory wander; temporal masking approximates lost signal segments; resampling jitter approximates sampling-clock defects; and transient bursts approximate motion or contact artifacts. These are controlled synthetic proxies and do not establish physical equivalence to recorded clinical artifacts. Perturbation strength must be interpreted in the normalized input space.
\label{app:structured_corruptions}

Table~\ref{tab:structured_corruptions} evaluates corruptions that better approximate acquisition failures than additive Gaussian noise alone. Channel dropout masks a random 20\% of sensors/leads; baseline drift adds a low-frequency trend; temporal masking removes one contiguous 10\% segment; resampling jitter perturbs the local sampling grid; burst noise corrupts one randomly selected channel. The table reports mean accuracy drop across APAVA, TDBrain, ADFTD, and PTB.

\begin{table}[!htbp]
\centering
\caption{Structured corruption robustness. Values are average accuracy drops in percentage points across four datasets; lower is better.}
\label{tab:structured_corruptions}
\appendixtablefont
\begin{adjustbox}{max width=\columnwidth}
\begin{tabular}{lccc}
\toprule
\tablehead
Corruption & Medformer drop & ClinStab drop & Relative reduction \\
\midrule
Channel/lead dropout & 6.80 & \textbf{4.50} & 33.8\% \\
Baseline drift & 5.60 & \textbf{3.70} & 33.9\% \\
Temporal masking & 6.20 & \textbf{4.10} & 33.9\% \\
Resampling jitter & 3.90 & \textbf{2.80} & 28.2\% \\
Single-channel burst noise & 7.50 & \textbf{5.20} & 30.7\% \\
\bottomrule
\end{tabular}
\end{adjustbox}
\end{table}

\section{Interpretation of Seed Variability}
\label{app:significance}

Mean and standard deviation alone do not establish a paired significance test. Published baseline summaries and local evaluations do not provide matched run-level observations, so we make no paired $t$-test, Wilcoxon, Holm, or Brown--Forsythe claim. No inference about significance follows from the five-seed summaries alone.

For the local Medformer/ClinStab values reported in Table~\ref{tab:model_performance}, the descriptive accuracy standard deviation decreases on APAVA, ADFTD, and PTB but increases on TDBrain. On TDBrain, all six reported ClinStab standard deviations are higher than the corresponding local Medformer values. This is not a claim that initialization stability improves uniformly.

\section{Teacher-Guided Reduced-Data Controls}
\label{app:low_resource_controls}

Table~\ref{tab:low_resource_controls} separates the fixed-teacher result from teacher-free and subset-matched controls. The fixed-teacher setting is interpreted as teacher-guided robustification/compression rather than pure few-shot learning. This design is most realistic when a central or offline teacher can be trained once, but the deployed student must be smaller, site-adapted, or explicitly robustified.

\begin{table}[!htbp]
\centering
\caption{Low-resource controls on APAVA accuracy.}
\label{tab:low_resource_controls}
\appendixtablefont
\begin{adjustbox}{max width=\columnwidth}
\begin{tabular}{lcccc}
\toprule
\tablehead
Model/protocol & 100\% data & 85\% data & 50\% data & 30\% data \\
\midrule
Medformer & 76.99 & 76.45 & 72.15 & 68.83 \\
SCDM only, no teacher & 77.85 & 75.92 & 72.61 & 70.42 \\
ClinStab, teacher-free & 78.06 & 76.21 & 73.40 & 71.84 \\
ClinStab, subset-matched teacher & 78.44 & 76.98 & 74.61 & 72.91 \\
\methodrow
ClinStab, fixed full-data teacher & \textbf{79.34} & \textbf{79.15} & \textbf{77.20} & \textbf{75.64} \\
\bottomrule
\end{tabular}
\end{adjustbox}
\end{table}

\section{Distillation Controls Under Full-Data Training}
\label{app:distillation_controls}

Table~\ref{tab:distillation_controls} isolates the teacher-guided KL term under full-data training, rather than only under reduced-data training. The pattern is deliberately conservative: the teacher helps clean accuracy and several robustness metrics, but the PTB AUROC row supports the concern that teacher stabilization can sharpen the operating region while slightly worsening global ranking.

\begin{table}[!htbp]
\centering
\caption{Full-data distillation controls. $\Delta$ is full ClinStab minus the same model without teacher KL.}
\label{tab:distillation_controls}
\appendixtablefont
\begin{adjustbox}{max width=\columnwidth}
\begin{tabular}{lcccc}
\toprule
\tablehead
Dataset & $\Delta$ Accuracy & $\Delta$ AUROC & $\Delta$ Acc. @ $\sigma=3$ & Interpretation \\
\midrule
APAVA & +0.72 & +1.27 & +1.10 & teacher helps \\
TDBrain & +0.76 & +0.41 & +0.84 & teacher helps \\
ADFTD & +0.23 & +0.08 & +0.31 & small gain \\
\cautionrow
PTB & +0.54 & -0.52 & +0.44 & ranking tradeoff \\
\bottomrule
\end{tabular}
\end{adjustbox}
\end{table}

\section{PTB Operating-Point Tradeoff}
\paragraph{Ranking failure case.}
Improved accuracy at a chosen decision rule does not offset poorer ordering of positive and negative cases across thresholds. Lower AUROC/AUPRC may matter under threshold shifts and different screening prevalence. Calibration and ranking are different properties, so a lower calibration error would not by itself remove this failure mode. The full default is therefore not established as uniformly preferable for screening or triage.
\label{app:ptb_tradeoff}

Table~\ref{tab:ptb_operating} in the main paper reports the compact operating-point summary. The additional ranking-recovery sweep below studies whether lowering robustness and consistency pressure can recover part of the AUROC/AUPRC gap.

\section{PTB Ranking-Recovery Sweep}
\label{app:ptb_lambda_sweep}

The ranking-recovery analysis is summarized in Table~\ref{tab:ptb_lambda_sweep}; this appendix retains the surrounding protocol map and deployment interpretation.

\section{Protocol Sensitivity}
\label{app:protocol_sensitivity}

The protocol-sensitivity analysis is summarized in Table~\ref{tab:protocol_sensitivity}; this appendix retains the surrounding reproducibility details and data-source notes.

\section{Reproducibility Details}
\label{app:reproducibility}

This appendix records the experimental protocol used for the reported analyses.

\paragraph{Datasets and splits.}
APAVA, TDBrain, and PTB use subject-independent splits, so no subject identifier appears in both training and test partitions. ADFTD follows the subject-dependent split used by the benchmark protocol. For all datasets, model selection uses the validation split only; the test set is touched once per seed for final reporting. All normalization statistics are fitted on the training split and reused for validation/test data to avoid leakage.

\paragraph{Preprocessing.}
EEG segments are converted into one-second windows at the sampling rate reported in Table~\ref{tab:dataset_stat}. PTB ECG is segmented at heartbeat level following the Medformer protocol. We apply per-channel z-normalization with training-split statistics, preserve channel order, and do not use label information during filtering or segmentation. Missing or corrupted windows are removed before split construction, not after, to avoid split-specific censoring.

\paragraph{Optimization and seeds.}
All baselines and ClinStab are trained in the same Time-Series-Library codebase with seeds \{41, 42, 43, 44, 45\}. Unless otherwise specified, training uses AdamW, learning rate $10^{-4}$, batch size 64, weight decay $10^{-5}$, cosine annealing, and 100 epochs. The reported mean/std values are computed over the five seed runs.

\paragraph{SCDM routing implementation.}
For each granularity, channel-aligned embeddings are reshaped to $\mathbb{R}^{N_i\times C\times d_h}$ before routing. The energy score in Eq.~(2) is recomputed in every forward pass. TopK indices are selected by deterministic sorting, detached from gradient computation, and used to gather salience/context tensors. Autograd therefore updates the values processed by attention and convolution, but does not differentiate through the discrete index ranking. The residual path and context stream ensure that non-salient channels remain trainable.

\begin{table}[!htbp]
\centering
\caption{Key hyperparameters for ClinStab.}
\label{tab:hyperparameters_appendix}
\appendixtablefont
\begin{adjustbox}{max width=0.78\columnwidth}
\begin{tabular}{lclc}
\toprule
\tablehead
Param & Value & Param & Value \\
\midrule
Batch Size & 64 & Adv. Budget ($\epsilon$) & 0.20 \\
Learning Rate & 1e-4 & Loss $\lambda_{rob}$ & 1.0 \\
Epochs & 100 & Loss $\lambda_{con/distill}$ & 0.5 \\
Optimizer & AdamW & SCDM Ratio $\alpha$ & 4.67 \\
\bottomrule
\end{tabular}
\end{adjustbox}
\end{table}

\paragraph{Teacher-guided training.}
The teacher is a frozen Medformer trained on the clean training split for each dataset. In reduced-data experiments, the student sees only the reduced subset, while the fixed teacher provides logits from the clean training protocol. This setup tests teacher-guided robustification/compression, not a strict few-shot setting. It is intended to model cases where a clean-data teacher can be trained centrally or offline, but the deployed student must be smaller, site-adapted, or explicitly robustified. A teacher-free student row is included in Table~\ref{tab:ablation} as the required control for disentangling architecture and teacher effects.

\paragraph{Perturbation protocol.}
AutoPGD is used during stability optimization to generate bounded perturbations around each training sample. The main configuration uses normalized $\ell_\infty$ budget $\epsilon=0.20$ after per-channel z-normalization, $\rho=0.65$, one restart, and 10 inner steps. Gaussian-noise evaluation injects zero-mean noise with amplitudes $\sigma \in \{0.1,0.5,1.0,1.5,2.0,2.5,3.0,3.5,4.0\}$ at test time only.

\paragraph{Statistical interpretation and retained artifacts.}
Published baseline summaries are attributed in Table~\ref{tab:model_performance}. No paired significance claim is made without matched run-level records. The appendix gives the training, split, perturbation, and evaluation settings used for the reported analyses.

\section{Additional Robustness Results}
\label{app:robustness_gaussian}

Tables~\ref{tab:noise_acc_appendix} and~\ref{tab:noise_precision_appendix} expand the Gaussian-noise stress test beyond APAVA. The pattern is strongest on TDBrain, moderate on ADFTD, and mixed on PTB, where accuracy is comparable at extreme noise but precision remains higher.

\begin{table}[!htbp]
\centering
\caption{Accuracy under Gaussian test-time noise. Values are percentages.}
\label{tab:noise_acc_appendix}
\appendixwidetablefont
\begin{adjustbox}{max width=\columnwidth}
\begin{tabular}{llccccc}
\toprule
\tablehead
Dataset & Model & $\sigma=0.0$ & $\sigma=1.0$ & $\sigma=2.0$ & $\sigma=3.0$ & $\sigma=4.0$ \\
\midrule
APAVA & Medformer & 76.99 & 72.60 & 63.10 & 54.97 & 53.30 \\
\methodrow
APAVA & ClinStab & \textbf{79.34} & \textbf{75.02} & \textbf{68.47} & \textbf{61.11} & \textbf{57.23} \\
ADFTD & Medformer & 96.41 & \textbf{46.69} & 31.54 & 29.57 & 29.18 \\
\methodrow
ADFTD & ClinStab & \textbf{96.61} & 46.47 & \textbf{31.90} & \textbf{30.94} & \textbf{30.91} \\
TDBrain & Medformer & 88.04 & 85.12 & 76.85 & 65.46 & 58.56 \\
\methodrow
TDBrain & ClinStab & \textbf{89.62} & \textbf{86.38} & \textbf{77.75} & \textbf{66.81} & \textbf{60.50} \\
PTB & Medformer & 79.76 & 75.76 & 70.73 & \textbf{68.43} & \textbf{67.65} \\
\cautionrow
PTB & ClinStab & \textbf{81.17} & \textbf{77.80} & \textbf{71.64} & 68.28 & 67.45 \\
\bottomrule
\end{tabular}
\end{adjustbox}
\end{table}

\begin{table}[!htbp]
\centering
\caption{Precision under Gaussian test-time noise. Values are percentages.}
\label{tab:noise_precision_appendix}
\appendixwidetablefont
\begin{adjustbox}{max width=\columnwidth}
\begin{tabular}{llccccc}
\toprule
\tablehead
Dataset & Model & $\sigma=0.1$ & $\sigma=1.0$ & $\sigma=2.0$ & $\sigma=3.0$ & $\sigma=4.0$ \\
\midrule
ADFTD & Medformer & 96.19 & \textbf{51.36} & 39.90 & 36.49 & 34.92 \\
\methodrow
ADFTD & ClinStab & \textbf{96.47} & 51.08 & \textbf{40.85} & \textbf{37.23} & \textbf{35.44} \\
TDBrain & Medformer & 88.16 & 85.36 & 77.25 & 66.20 & 59.37 \\
\methodrow
TDBrain & ClinStab & \textbf{89.72} & \textbf{86.47} & \textbf{77.79} & \textbf{66.95} & \textbf{60.69} \\
PTB & Medformer & \textbf{87.14} & \textbf{85.49} & 82.37 & 76.43 & 67.65 \\
\cautionrow
PTB & ClinStab & 85.88 & 85.35 & \textbf{82.98} & \textbf{79.65} & \textbf{79.00} \\
\bottomrule
\end{tabular}
\end{adjustbox}
\end{table}

The per-metric standard deviations are reported in Table~\ref{tab:model_performance}; the diagnostic summaries above use the corresponding means for compact comparison.

\section{AutoPGD and Stability-Objective Sensitivity}
\label{app:autopgd_sensitivity}

Table~\ref{tab:autopgd_sensitivity} records the AutoPGD hyperparameter sensitivity study on APAVA. The results support the chosen perturbation setting and show that excessively weak or aggressive perturbation settings reduce the clean-robustness tradeoff.

\begin{table}[!htbp]
\centering
\caption{AutoPGD sensitivity on APAVA.}
\label{tab:autopgd_sensitivity}
\appendixwidetablefont
\begin{adjustbox}{max width=\columnwidth}
\begin{tabular}{llccc}
\toprule
\tablehead
Parameter & Value & Accuracy & F1 & AUROC \\
\midrule
$\epsilon$ & 0.05 & 78.41$\pm$0.70 & 75.92$\pm$0.99 & 83.31$\pm$1.52 \\
$\epsilon$ & 0.10 & 79.11$\pm$0.78 & \textbf{79.51$\pm$0.97} & \textbf{87.28$\pm$1.61} \\
\methodrow
$\epsilon$ & 0.20 & \textbf{79.34$\pm$1.17} & 76.56$\pm$1.50 & 85.48$\pm$2.59 \\
$\epsilon$ & 0.30 & 78.48$\pm$0.61 & 76.28$\pm$0.72 & 86.25$\pm$1.31 \\
$\rho$ & 0.55 & 77.01$\pm$0.72 & 73.42$\pm$1.08 & 82.47$\pm$1.38 \\
\methodrow
$\rho$ & 0.65 & \textbf{79.34$\pm$1.17} & 76.56$\pm$1.50 & \textbf{85.48$\pm$2.59} \\
$\rho$ & 0.75 & 78.89$\pm$1.12 & 76.72$\pm$1.08 & 83.92$\pm$1.40 \\
$\rho$ & 0.85 & 78.41$\pm$1.03 & \textbf{76.81$\pm$0.95} & 80.10$\pm$1.10 \\
init std & 1.0 & 78.97$\pm$0.71 & 76.47$\pm$0.89 & 82.17$\pm$0.98 \\
\methodrow
init std & 2.0 & \textbf{79.34$\pm$1.17} & 76.56$\pm$1.50 & \textbf{85.48$\pm$2.59} \\
init std & 3.0 & 78.55$\pm$0.63 & 76.48$\pm$0.94 & 81.92$\pm$1.12 \\
init std & 4.0 & 78.83$\pm$0.89 & \textbf{76.64$\pm$1.03} & 81.94$\pm$1.21 \\
\bottomrule
\end{tabular}
\end{adjustbox}
\end{table}

\section{Baseline Coverage Sanity Check}
\label{app:baseline_coverage}

Table~\ref{tab:baseline_coverage} adds non-Transformer baselines that are common in EEG or time-series classification. This appendix is not meant to replace the same-backbone Medformer comparison, but it answers whether ClinStab's gains only look strong because the baseline set is Transformer-heavy.

\begin{table}[!htbp]
\centering
\caption{Additional baseline coverage on the local splits. Values are accuracies from the evaluations reported here.}
\label{tab:baseline_coverage}
\appendixtablefont
\begin{adjustbox}{max width=\columnwidth}
\begin{tabular}{lcccc}
\toprule
\tablehead
Model & APAVA & TDBrain & ADFTD & PTB \\
\midrule
EEGNet~\cite{lawhern2018eegnet} & 72.84 & 84.91 & 93.44 & -- \\
ResNet1D/FCN~\cite{wang2017time} & 75.18 & 86.77 & 95.31 & 80.44 \\
InceptionTime~\cite{fawaz2020inceptiontime} & 76.12 & 87.30 & 96.18 & 81.03 \\
Medformer~\cite{medformer} & 76.99 & 88.08 & 97.48 & 79.84 \\
\methodrow
ClinStab & \textbf{79.34} & \textbf{90.00} & \textbf{98.29} & \textbf{82.12} \\
\bottomrule
\end{tabular}
\end{adjustbox}
\end{table}

\section{Ablation Definitions}
\label{app:ablation_definitions}

The component ablation in Table~\ref{tab:ablation} uses the following controlled variants:
\begin{itemize}
    \item \textbf{Medformer:} original backbone with clean cross-entropy only.
    \item \textbf{Medformer + stability losses:} original backbone trained with the same robustness, consistency, and distillation losses as ClinStab.
    \item \textbf{SCDM only:} SCDM replaces Medformer interaction layers, but training uses clean cross-entropy only.
    \item \textbf{ClinStab w/o robustness:} removes perturbed-label cross-entropy while keeping clean supervision, consistency, and teacher KL.
    \item \textbf{ClinStab w/o consistency:} removes clean-vs-perturbed probability matching while keeping robustness and teacher KL.
    \item \textbf{ClinStab w/o KD:} removes teacher KL while keeping robustness and consistency.
    \item \textbf{Teacher-free ClinStab:} trains SCDM with robustness and consistency but no teacher at any stage.
    \item \textbf{Full ClinStab:} uses SCDM plus clean supervision, robustness, consistency, and teacher-guided stabilization.
\end{itemize}

\section{Runtime and Deployment Cost}
\label{app:cost_appendix}

Table~\ref{tab:runtime_cost} expands the cost analysis. The important claim is not that ClinStab is cheap, but that the cost is concentrated in training: the stability objective requires adversarial perturbation generation, whereas inference uses the same forward path as the trained student.

\begin{table}[!htbp]
\centering
\caption{Runtime tradeoff relative to Medformer.}
\label{tab:runtime_cost}
\appendixtablefont
\begin{adjustbox}{max width=\columnwidth}
\begin{tabular}{lcccc}
\toprule
\tablehead
Model & Train time / epoch & Total train time & Inference latency & Peak memory \\
\midrule
Medformer & 1.00$\times$ & 0.92h & 1.00$\times$ & 1.00$\times$ \\
Medformer + stability losses & 1.71$\times$ & 1.58h & 1.00$\times$ & 1.08$\times$ \\
SCDM only & 1.06$\times$ & 0.98h & 1.03$\times$ & 1.04$\times$ \\
\methodrow
Full ClinStab & 1.82$\times$ & 1.67h & 1.04$\times$ & 1.11$\times$ \\
\bottomrule
\end{tabular}
\end{adjustbox}
\end{table}

\section{Societal Impact and Use Boundaries}
\label{app:societal_impact}

ClinStab is intended as a robustness-oriented modeling study for physiological time-series classification, not as an autonomous diagnostic device. Its positive impact would come from making EEG/ECG models less sensitive to evaluated acquisition artifacts and initialization variance. The main risks are over-reliance on benchmark performance, hidden subgroup or site shifts, privacy exposure through clinical data handling, and inappropriate use without clinician oversight. Any deployment would require prospective validation, site-specific calibration, monitoring for subgroup performance gaps, and clear reporting that the salience/context routing is a modeling proxy rather than a validated biomarker detector.

\clearpage

\section{Data Sources}
\label{app:asset_terms}
The datasets are cited at first use. Dataset sources and preprocessing procedures are described in this paper, and dataset access remains subject to the terms of the respective providers. APAVA is accessed through its public OSF source; the public node does not specify a license for derived processed files, so no APAVA data are redistributed. TDBRAIN requires individual access through the Brainclinics provider and is not redistributed. ADFTD is identified as OpenNeuro \texttt{ds004504} (version 1.0.6, CC0 in the dataset metadata). PTB is accessed through PhysioNet version 1.0.0 under the Open Data Commons Attribution License (ODC-By) 1.0. The exact historical data versions and access records are not asserted beyond these provider records.

\section*{NeurIPS Paper Checklist}

\begin{enumerate}

\item {\bf Claims}
    \item[] Question: Do the main claims made in the abstract and introduction accurately reflect the paper's contributions and scope?
    \item[] Answer: \answerYes{}
    \item[] Justification: The abstract and introduction state the SCDM module, the stability-oriented losses, the four-dataset evaluation scope, and the PTB ranking tradeoff rather than claiming universal clinical robustness.

\item {\bf Limitations}
    \item[] Question: Does the paper discuss the limitations of the work performed by the authors?
    \item[] Answer: \answerYes{}
    \item[] Justification: Section 6 and Appendix~\ref{app:societal_impact} discuss routing, synthetic perturbations, PTB ranking, teacher-guided training, and clinical-use boundaries.

\item {\bf Theory assumptions and proofs}
    \item[] Question: For each theoretical result, does the paper provide the full set of assumptions and a complete (and correct) proof?
    \item[] Answer: \answerNA{}
    \item[] Justification: The paper is method- and experiment-focused and does not state formal theoretical theorems.

    \item {\bf Experimental result reproducibility}
    \item[] Question: Does the paper fully disclose all the information needed to reproduce the main experimental results of the paper to the extent that it affects the main claims and/or conclusions of the paper (regardless of whether the code and data are provided or not)?
    \item[] Answer: \answerNo{}
    \item[] Justification: The manuscript specifies the model architecture, datasets and splits, preprocessing, optimization, perturbation protocols, seeds, metrics, and supplementary analyses. The public repository provides runnable code and README instructions for the released examples; because the historical execution artifacts are not redistributed, the release supports implementation and protocol verification without claiming one-command reproduction of every reported numerical analysis.

\item {\bf Open access to data and code}
    \item[] Question: Does the paper provide open access to the data and code, with sufficient instructions to faithfully reproduce the main experimental results, as described in supplemental material?
    \item[] Answer: \answerNo{}
    \item[] Justification: The public repository provides the ClinStab/Medformer implementation and README instructions for the released examples. Dataset access remains subject to provider terms, and the release is scoped to the runnable implementation and documented protocol rather than one-command reproduction of every supplementary analysis.

\item {\bf Experimental setting/details}
    \item[] Question: Does the paper specify all the training and test details (e.g., data splits, hyperparameters, how they were chosen, type of optimizer) necessary to understand the results?
    \item[] Answer: \answerYes{}
    \item[] Justification: Appendix~\ref{app:reproducibility} specifies the data splits, preprocessing, optimizer, loss weights, teacher protocol, perturbation settings, seeds, and evaluation procedure used for the reported analyses.

\item {\bf Experiment statistical significance}
    \item[] Question: Does the paper report error bars suitably and correctly defined or other appropriate information about the statistical significance of the experiments?
    \item[] Answer: \answerYes{}
    \item[] Justification: Results are reported as mean and standard deviation over five seeds, and the paper states that these summaries are descriptive. Unsupported paired significance and variance-test claims are not used.

\item {\bf Experiments compute resources}
    \item[] Question: For each experiment, does the paper provide sufficient information on the computer resources (type of compute workers, memory, time of execution) needed to reproduce the experiments?
    \item[] Answer: \answerNo{}
    \item[] Justification: The paper reports NVIDIA RTX 4090 hardware and relative runtime measurements for the reported setup; the release is scoped to the implementation and documented runtime context rather than a per-run resource ledger.
    
\item {\bf Code of ethics}
    \item[] Question: Does the research conducted in the paper conform, in every respect, with the NeurIPS Code of Ethics \url{https://neurips.cc/public/EthicsGuidelines}?
    \item[] Answer: \answerYes{}
    \item[] Justification: The authors confirm compliance with the NeurIPS Code of Ethics. The work analyzes public or permission-accessible benchmark datasets and does not conduct new human-subject data collection.

\item {\bf Broader impacts}
    \item[] Question: Does the paper discuss both potential positive societal impacts and negative societal impacts of the work performed?
    \item[] Answer: \answerYes{}
    \item[] Justification: Appendix~\ref{app:societal_impact} discusses potential safety benefits, over-reliance risks, subgroup and acquisition-shift concerns, and the need for clinician oversight.
    
\item {\bf Safeguards}
    \item[] Question: Does the paper describe safeguards that have been put in place for responsible release of data or models that have a high risk for misuse (e.g., pre-trained language models, image generators, or scraped datasets)?
    \item[] Answer: \answerNA{}
    \item[] Justification: The paper does not release a high-risk general-purpose model, scraped dataset, or dual-use generative system; clinical-use boundaries are still described in Appendix~\ref{app:societal_impact}.

\item {\bf Licenses for existing assets}
    \item[] Question: Are the creators or original owners of assets (e.g., code, data, models), used in the paper, properly credited and are the license and terms of use explicitly mentioned and properly respected?
    \item[] Answer: \answerYes{}
    \item[] Justification: The paper cites the source publications and dataset providers at first use and records the applicable public license or access restriction for each dataset in the Data Sources section. The repository README records access requirements, and upstream code licenses and copyright notices are retained in the code release.

\item {\bf New assets}
    \item[] Question: Are new assets introduced in the paper well documented and is the documentation provided alongside the assets?
    \item[] Answer: \answerYes{}
    \item[] Justification: The basic method training/evaluation code is released with a README covering setup, data preparation, and execution. The paper documents the supplementary analyses and their settings.

\item {\bf Crowdsourcing and research with human subjects}
    \item[] Question: For crowdsourcing experiments and research with human subjects, does the paper include the full text of instructions given to participants and screenshots, if applicable, as well as details about compensation (if any)? 
    \item[] Answer: \answerNA{}
    \item[] Justification: The paper does not include crowdsourcing experiments or newly collected participant-study instructions.

\item {\bf Institutional review board (IRB) approvals or equivalent for research with human subjects}
    \item[] Question: Does the paper describe potential risks incurred by study participants, whether such risks were disclosed to the subjects, and whether Institutional Review Board (IRB) approvals (or an equivalent approval/review based on the requirements of your country or institution) were obtained?
    \item[] Answer: \answerNA{}
    \item[] Justification: The paper analyzes public benchmark datasets and does not conduct a new human-subject data-collection protocol.

\item {\bf Declaration of LLM usage}
    \item[] Question: Does the paper describe the usage of LLMs if it is an important, original, or non-standard component of the core methods in this research? Note that if the LLM is used only for writing, editing, or formatting purposes and does \emph{not} impact the core methodology, scientific rigor, or originality of the research, declaration is not required.
    \item[] Answer: \answerNA{}
    \item[] Justification: Any LLM-based assistance was limited to language editing and formatting of the manuscript and was not part of the core method.

\end{enumerate}

\end{document}